\documentclass{article}

\usepackage{iclr2027_conference,times}

\usepackage{amsmath}
\usepackage{amssymb}
\usepackage{booktabs}
\usepackage{multirow}
\usepackage{graphicx}
\usepackage{hyperref}
\usepackage{url}
\usepackage{xspace}
\usepackage[table]{xcolor}
\usepackage{enumitem}
\usepackage{caption}
\usepackage{subcaption}
\usepackage{wrapfig}
\usepackage{tabularx}
\usepackage{titletoc}
\usepackage{fancyhdr}

\newsavebox{\drivaerScalingPlot}
\newlength{\drivaerPanelHeight}

\fancypagestyle{appendixnav}{
    \fancyhf{}
    \renewcommand{\headrulewidth}{0pt}
    \renewcommand{\footrulewidth}{0pt}

    \fancyfoot[L]{\footnotesize
        \hyperlink{appendix-toc}{Back to Table of Contents}}
    \fancyfoot[C]{\thepage}
    \fancyfoot[R]{\footnotesize
        \hyperlink{Doc-Start}{Back to the First Page}}
}

\newcommand{\firstpagefootnote}{%
    \begingroup
    \renewcommand{\thefootnote}{\fnsymbol{footnote}}%
    \footnotetext[0]{%
        \textsuperscript{*}Equal contribution.
        \quad
        \textsuperscript{$\dagger$}Corresponding author.
        \hfill
       Code:
\href{https://github.com/pcollect/GEAR}
{\texttt{github.com/pcollect/GEAR}}%
    }%
    \endgroup
}

\newcommand{\ours}{GEAR\xspace}

\title{
Geometry Conditioning in Neural Operators
through Representation Alignment
}

\author{
\textbf{Weihan Zhang}$^{1,*}$
\quad
\textbf{Peijia Lin}$^{1,2,*}$
\\
\textbf{Xuan Zhao}$^{1}$
\quad
\textbf{Yuqi Chen}$^{3}$
\quad
\textbf{Jun Tao}$^{1,\dagger}$
\\[0.3em]
{\normalfont
$^{1}$Sun Yat-sen University
\quad
$^{2}$Shanghai Innovation Institute
\quad
$^{3}$Hong Kong Baptist University}
}

\iclrfinalcopy

\begin{document}

\maketitle

\firstpagefootnote

\begin{abstract}
Neural operators provide efficient surrogates for physical simulation by learning mappings from problem specifications to solution fields. However, effectively incorporating geometric information into these models often relies on specialized architectural mechanisms, tightly coupling geometry handling with the underlying operator design. In this work, we explore a different perspective: geometry can guide operator learning independently of the operator architecture. We introduce GEometry-aware Alignment of Representations (\ours), a lightweight regularization framework that treats geometry as a relational training prior. Rather than matching representations to predefined geometric embeddings, \ours aligns their local relations with those defined by geometry, enabling lightweight geometric guidance directly during training. To balance geometric guidance with the physical prediction objective, \ours suppresses alignment updates that conflict with the physical prediction objective, allowing geometric structure to guide learning without over-constraining task-specific features. This decouples geometry-aware learning from architectural design and enables the same training strategy to be applied across neural operator backbones. Experiments across multiple operator architectures and simulation datasets involving varying geometries demonstrate consistent improvements in predictive performance.
\end{abstract}

\section{Introduction}

Physical simulation typically relies on numerical solvers to repeatedly solve governing partial differential equations (PDEs), which can be computationally expensive for large-scale or many-query settings~\citep{umetani2018learning}. Neural simulators provide an efficient alternative by learning direct mappings from problem specifications to physical solution fields~\citep{li2020FNO,wang2023scientific,wu2026geopt}. Among them, neural operators learn mappings between function spaces, enabling a single model to approximate families of PDE solutions across varying geometries, boundary conditions, and physical parameters. Their efficient inference has made them attractive for simulation-intensive scientific and engineering applications~\citep{altair2026physicsai,ansys2026simai}.

However, generalization across complex and irregular geometries remains challenging for neural operators. Real-world physical domains often deviate from the regular grids on which many operator architectures are naturally defined. Recent work has addressed this issue through geometry-aware coordinate mappings~\citep{li2020FNO,li2025geometric}, operators on unstructured meshes~\citep{li2023GINO,Bryutkin2024hamlet}, and latent geometry conditioning mechanisms~\citep{wu2024transolver,li2023GINO}. More recent approaches further inject geometric context into intermediate representations through cross-attention~\citep{adams2025geotransolver,zhang2026cheap} or repeated geometry updates across network layers~\cite{xia2026forgetting,zeng2026coevol}. Despite their differences, these approaches generally rely on explicit geometry-conditioning mechanisms to shape intermediate representations, coupling the use of geometric priors with dedicated architectural designs.

\textbf{Our approach.}
In this work, we investigate geometry handling from the perspective of representation learning, rather than architectural conditioning. Recent advances in representation alignment, such as REPA, show that intermediate representations can be effectively shaped by informative external representations without modifying the underlying model architecture~\citep{yu2025repa,wang2026haste,singh2026iREPA}.
Our key premise is that geometric information need not be explicitly injected throughout a neural operator to influence its internal representations. Instead, geometry can serve as a training-time prior that guides how physical representations are organized. To this end, we introduce GEometry-aware Alignment of Representations (\ours), a lightweight regularization framework that aligns intermediate features with local geometric relations while leaving the underlying operator architecture unchanged. Unlike conventional representation alignment with a predefined target embedding, geometry specifies relational structure among spatial points rather than a unique feature representation. \ours therefore aligns intermediate features with these geometric relations while suppressing alignment updates that conflict with the prediction objective.

Recent findings on representation alignment suggest that auxiliary alignment can be particularly beneficial early in training, but may become less useful or even restrictive as task-specific representations develop~\citep{wang2026haste}. Motivated by this observation, we do not assume that geometric alignment should persist throughout optimization. Instead, we treat geometry as a transient training prior and assess whether its updates remain beneficial to the prediction objective across batches, progressively reducing the alignment when this utility declines. This allows geometric guidance to shape representation learning when useful, while leaving later optimization increasingly driven by the physical prediction task. Based on our analysis, we evaluate our scheme across multiple neural operator architectures and geometry-dependent physical simulation tasks. Across these settings, \ours consistently provides competitive or improved predictive performance while preserving the original inference architecture. Further analyses examine the effect of geometric alignment during training, supporting the use of geometry as a transient representation-learning prior. We highlight the main contributions of this paper below:

    
    

\begin{itemize}
    \item We introduce a simple training-time representation alignment framework for geometry-aware neural operators that aligns intermediate neural operator representations without requiring geometry-specific architectural design.

    \item We formulate geometry as a relational prior rather than a predefined target embedding, enabling architecture-independent alignment without relying on separately pretrained geometry representations.

    \item We further regulate geometric guidance and demonstrate improvements across multiple neural operator backbones and simulation datasets.
\end{itemize}

\section{Related Work}

This section reviews related studies on neural operators for physical simulation and approaches to incorporating geometric information into their representations. We also discuss relevant advances in geometric guidance and relational representation learning to contextualize our approach.

\subsection{Neural simulators}

\textbf{Neural operators.}
A wide range of neural architectures have been developed for data-driven physical simulation~\citep{raissi2020hidden,pfaff2021MeshGraphNet,wu2026geopt}. Among them, neural operators have emerged as a prominent paradigm that formulates physical simulation as learning mappings between function spaces, enabling direct approximation of solution operators for partial differential equations (PDEs)~\citep{kovachki2023neural}. Representative approaches include the Fourier Neural Operator (FNO)~\citep{li2020FNO} and its variants~\citep{li2023geofno,wu2023LSM}, which parameterize integral operators through efficient transformations in the Fourier domain.
To extend neural operators beyond regular grids, subsequent works have introduced graph-based formulations and other geometry-aware architectures for irregular domains and unstructured meshes~\citep{li2023GINO,sarkar2024sp2gno,pfaff2021MeshGraphNet}. By representing spatial interactions through flexible neighborhoods or mesh connectivity, these methods broaden neural operator learning to more general physical discretizations.

\textbf{Attention-based physical simulation.}
Beyond spectral and graph-based formulations, recent studies~\citep{zeng2026coevol,luo2025transolverplus,nabian2026automotive} have explored attention mechanisms~\citep{vaswani2017attention} for neural simulation, leveraging their flexibility in modeling long-range interactions among spatially distributed physical states~\citep{kovachki2023neural}. However, directly applying standard self-attention to dense physical fields incurs quadratic computational and memory costs with respect to the number of spatial elements. To improve scalability, Galerkin Transformer~\citep{cao2021GALERKIN} reformulates attention through a Galerkin-type projection. FactFormer~\citep{li2023factformer} exploits structural properties of physical domains to further reduce computational overhead.
GNOT~\citep{hao2023gnot} introduces a Transformer-based neural operator with heterogeneous attention to handle irregular meshes and multiple physical inputs.
Transolver~\citep{wu2024transolver} introduces latent physical states to mediate interactions among mesh elements, achieving competitive accuracy and scalability across complex simulation and engineering design tasks.
Recent studies further improve the efficiency of attention-based neural operators through linearized or low-rank formulations, such as LinearNO~\citep{hu2026linearNO} and low-rank spatial attention~\citep{yang2026lowrank}, which reduce the cost of global interaction modeling while preserving long-range dependencies.

\subsection{Geometry Integration in Neural Operators}

Beyond advances in operator architectures, increasing attention has been devoted to explicitly incorporating geometric information into neural operators~\citep{li2023geofno,li2023GINO,cheng2024reference}. Early approaches primarily accommodate geometric variability through domain transformations or geometry-aware mappings, while more recent studies explore using geometry as persistent contextual information throughout deep operator networks~\citep{adams2025geotransolver,zhang2026cheap}.
GeoTransolver~\citep{adams2025geotransolver} constructs multi-scale geometric context, which is repeatedly queried by latent physical states through cross-attention across network layers. Similarly, Zhang~et~al.~\citep{zhang2026cheap} pretrain latent geometry representations from geometry-only data and integrate them into downstream neural operators through cross-attention, allowing physical prediction to directly query pretrained geometric features.
Beyond using fixed geometric conditioning, CoEvol-NO~\citep{zeng2026coevol} jointly evolves coordinate representations and latent physical states across layers, allowing geometric context to be progressively adapted along with the physical representation.
Finally, Xia~et~al.~\citep{xia2026forgetting} identify geometry forgetting in deep neural operators and show that reinjecting geometric information can mitigate this effect, although the optimal injection strategy varies across architectures and network depths.
Beyond neural operators, MASIV~\citep{zhao2025masiv} explores geometric guidance for video-based physical system identification.
Relational Knowledge Distillation~\citep{park2019relational} and Similarity-Preserving Knowledge Distillation~\citep{tung2019similarity} further demonstrate the effectiveness of transferring structural relations between learned representations.
These studies provide complementary perspectives on geometric supervision and relational representation learning.


\textbf{Comparison with existing works.}
Unlike geometry-aware operators that rely on architectural conditioning or repeated reinjection, \ours uses geometry as a training-time prior to guide intermediate representations.
Different from teacher-based relational distillation, \ours constructs alignment targets directly from geometric relations for neural operators and adaptively regulates their influence according to the prediction objective.

\section{Methodology}

This section introduces \ours and describes how geometric structure is incorporated into neural operator training through representation alignment. We first present the overall formulation, then detail the geometry-aware alignment strategy and the adaptive mechanism for controlling geometric guidance during optimization.

\subsection{Overview}

We consider neural operators that predict physical solution fields over geometrically varying domains. Given spatial coordinates $\mathbf X$ and physical conditions $\mathbf c$, the operator produces the corresponding solution field $\hat{\mathbf y}=F_\theta(\mathbf X,\mathbf c)$. The model is trained to match the reference field $\mathbf y$ through the task objective
\begin{equation}
\mathcal L_{\mathrm{task}}
=
\mathbb E_{(\mathbf X,\mathbf c,\mathbf y)\sim\mathcal D}
\left[
\ell\!\left(F_\theta(\mathbf X,\mathbf c),\mathbf y\right)
\right],
\end{equation}
where $\ell$ denotes the prediction loss for the physical field. During this process, the operator forms intermediate point-wise representations $\mathbf H=[\mathbf h_1,\ldots,\mathbf h_N]^\top\in\mathbb R^{N\times d}$, which encode evolving physical states used for prediction. Rather than modifying operators to repeatedly inject geometric information, we use the geometric structure associated with $\mathbf X$ to regularize these representations during training.

Unlike representation alignment with a predefined target embedding, geometry does not uniquely specify what each $\mathbf h_i$ should encode. Instead, it provides relational structure among spatial points, indicating which points should be represented more similarly than others. We therefore formulate geometric guidance as a relational alignment problem: geometry defines a target relation over a local candidate set, and the hidden representations are encouraged to preserve the same structure.

\begin{figure*}
    \centering
    \includegraphics[width=0.9\linewidth]{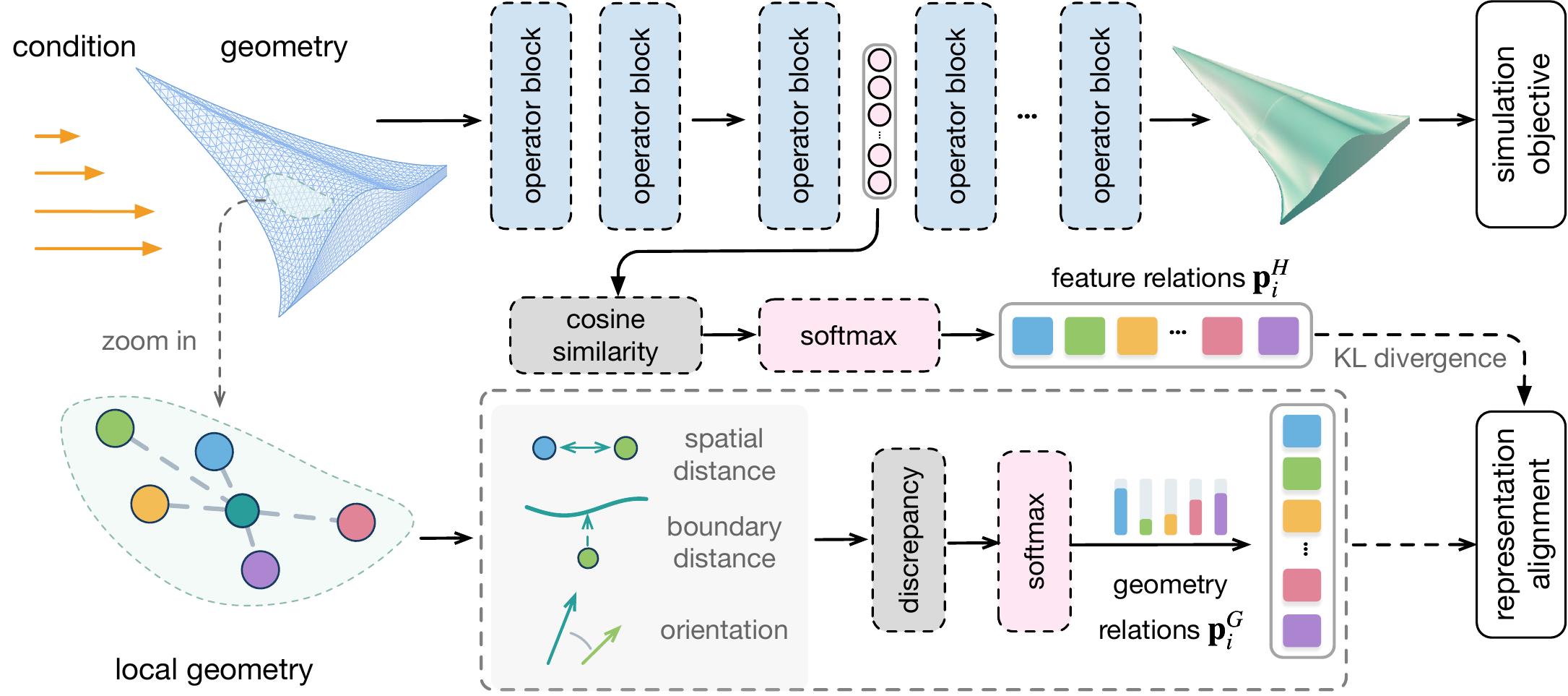}
    \caption{Overview of the geometry-aware alignment in \ours. Given geometry and physical conditions, the neural operator predicts the simulation field through its original backbone. During training, local geometric relations are constructed from spatial and structural cues, while intermediate features induce corresponding representation relations. The two distributions are aligned by KL divergence, allowing geometric structure to guide representation learning.}
    \label{fig:pipeline}
\end{figure*}

\subsection{geometry-aware alignment}
\label{subsection:geometry-aware alignment}

To construct geometric supervision, we first define a local candidate set $\mathcal C_i$ for each point $i$ using multi-scale voxel grids~\cite{adams2025geotransolver} and characterize its relation to nearby candidates using local geometric cues. 
Beyond Euclidean proximity, we incorporate structural information commonly used in geometry-aware operator modeling, such as distance-to-boundary and orientation-related features~\citep{li2023GINO,kim2026eqgino}. Let $D_{ij}^{G}$ denote the resulting geometric discrepancy between points $i$ and $j$. Rather than treating these discrepancies as independent pairwise constraints, we normalize them over the candidate set to describe relative geometric organization around each point:
\begin{equation}
\mathbf p_i^{G}
=
\operatorname{softmax}_{j\in\mathcal C_i}
\left(-D_{ij}^{G}\right).
\end{equation}
This distribution serves as the geometric alignment target, assigning larger probability to candidates that are more closely related to point $i$.

The intermediate representation induces a corresponding relation in feature space. Since geometry does not prescribe a unique feature vector for each point, directly matching geometric descriptors would impose an unnecessarily specific target on the hidden representation. Instead, we ask whether the learned features preserve the same relative organization: candidates with stronger geometric relations should also exhibit greater similarity in the hidden space. We therefore define
\begin{equation}
\mathbf p_i^{H}
=
\operatorname{softmax}_{j\in\mathcal C_i}
\left(
\frac{\operatorname{sim}(\mathbf h_i,\mathbf h_j)}{\tau}
\right),
\end{equation}
where $\operatorname{sim}(\cdot,\cdot)$ denotes cosine similarity and $\tau$ controls the concentration of the distribution. \ours then aligns the geometry-induced and representation-induced relations through
\begin{equation}
\mathcal L_{\mathrm{align}}
=
\mathbb E_{(\mathbf X,\mathbf c)\sim\mathcal D,\;i\sim\mathcal V}
\left[
D_{\mathrm{KL}}
\left(
\mathbf p_i^{G}\,\|\,\mathbf p_i^{H}
\right)
\right],
\end{equation}
where $\mathcal V$ denotes the set of points with valid candidate relations. In this way, geometric supervision constrains the local organization of the representation rather than its exact feature values, leaving the hidden space free to retain information required for physical prediction.

Let $\mathbf t_i=\nabla_{\mathbf h_i}\mathcal L_{\mathrm{task}}$ and $\mathbf a_i=\nabla_{\mathbf h_i}\mathcal L_{\mathrm{align}}$ denote the task and alignment gradients, respectively. Their cosine similarity measures whether geometric alignment agrees with the prediction objective at point $i$. When $\cos(\mathbf t_i,\mathbf a_i)<0$, we remove the component of the alignment gradient~\citep{yu2020gradient} that opposes the task direction:
\begin{equation}
\tilde{\mathbf a}_i
=
\mathbf a_i
-
\|\mathbf a_i\|_2
\cos(\mathbf t_i,\mathbf a_i)
\hat{\mathbf t}_i,
\end{equation}
where $\hat{\mathbf t}_i=\mathbf t_i/\|\mathbf t_i\|_2$. When the two gradients are compatible, $\mathbf a_i$ is retained unchanged. This operation removes only the conflicting component while preserving the remaining geometric guidance.

Then, the geometric alignment can be incorporated as a regularizer on top of the original prediction objective. The overall training objective is
\begin{equation}
\mathcal L
=
\mathcal L_{\mathrm{task}}
+
\lambda\mathcal L_{\mathrm{align}},
\end{equation}
where $\lambda$ controls the strength of geometric supervision. Unlike standard joint optimization, however, \ours does not directly propagate the raw gradient of $\mathcal L_{\mathrm{align}}$ through the intermediate representation. Instead, it uses the filtered gradient $\tilde{\mathbf a}_i$, so that geometric alignment contributes only through directions compatible with physical prediction. The resulting representation-level update can be written as
\begin{equation}
\mathbf g_i
=
\mathbf t_i+\lambda\tilde{\mathbf a}_i.
\end{equation}
This retains the simplicity of an auxiliary alignment objective while preventing geometric supervision from overriding task-specific representation learning.

Together, these steps make geometric alignment selective rather than prescriptive. The relational objective encourages the hidden space to respect local geometric structure, while gradient filtering prevents this supervision from overriding the prediction objective.

\subsection{Adaptive Geometric Guidance}

The alignment above determines how geometry influences the representation, but still assumes that its contribution remains equally useful throughout training. Recent studies suggest that auxiliary representation alignment can become less beneficial as task-specific representations gradually emerge~\citep{wang2026haste}. Motivated by this observation, we treat geometric alignment as a transient source of supervision and adapt its strength according to its utility to the prediction objective.

Since local conflicts have already been resolved in the representation space, we further examine whether the resulting geometric update remains useful beyond the batch from which it is obtained. Specifically, we compute the filtered geometric update from one training batch $B_a$ and compare it with the task gradient evaluated on another batch $B_b$. Let $\mathbf d_a=\mathbf J_a^\top\tilde{\mathbf a}_a$ denote the resulting parameter-space geometric update, where $\tilde{\mathbf a}_a$ is the filtered alignment gradient and $\mathbf J_a$ maps the intermediate representation to model parameters. Similarly, $\mathbf g_b=\nabla_\theta\mathcal L_{\mathrm{task}}(B_b)$ denotes the parameter-space gradient of the physical prediction objective on $B_b$. We define the cross-batch utility as
\begin{equation}
u_e=\cos(\mathbf d_a,\mathbf g_b).
\end{equation}
A positive $u_e$ indicates that the geometric update derived from $B_a$ is also directionally consistent with task optimization on $B_b$, whereas a negative value suggests potential interference. In this way, the utility reflects whether geometric guidance remains beneficial beyond its immediate training batch rather than merely fitting the local alignment objective.

Because estimates from individual batch pairs can be noisy, we maintain an exponentially smoothed utility $\bar u_e=\beta\bar u_{e-1}+(1-\beta)u_e$. This signal controls an internal guidance state $z_e\in[0,1]$,
\begin{equation}
z_{e+1}
=
\operatorname{clip}_{[0,1]}
\left(
z_e+\eta_s\tanh\left(\frac{\bar u_e}{T_u}\right)
\right),
\end{equation}
where $\eta_s$ controls the adaptation rate and $T_u$ determines the sensitivity to utility changes.
Starting from $z_0=s_0=1$, we define the effective guidance strength as
\begin{equation}
s_{e+1}=\min(s_e,z_{e+1}).
\end{equation}
This ensures that $s_e$ is non-increasing, preventing geometric guidance from being reintroduced once withdrawn.
We use $s_e$ to modulate the alignment weight $\lambda$ defined in~Section~\ref{subsection:geometry-aware alignment}, allowing \ours to progressively shift from geometry-guided representation learning toward optimization dominated by the original prediction objective.

\section{EXPERIMENTS}

In this section, we introduce the simulation datasets and neural operator baselines, followed by quantitative and qualitative evaluations. Additional experimental details are provided in the Appendix~\ref{appendix:details}.

\textbf{Simulation datasets.} 
We evaluate our method on five 3D simulation datasets covering aerodynamic, hydrodynamic, and structural impact problems. DrivAerML~\citep{ashton2024drivaerml} contains high-fidelity automotive CFD simulations over varying vehicle geometries, while NASA-CRM~\citep{bekemeyer2025surrogate} and AirCraft~\citep{luo2025transolverplus} cover aircraft aerodynamics under variations in geometry and operating conditions. These aerodynamic datasets involve predicting physical quantities such as surface pressure and surrounding flow fields. DTCHull~\citep{bagazinski2023shipgen} considers ship hydrodynamics over parametrically generated hull geometries and varying yaw angles, with RANS simulations performed using OpenFOAM~\citep{jasak2009openfoam} to obtain time-averaged surface pressure and flow velocity. Car-Crash~\citep{wu2026geopt} models structural impact under different collision angles using OpenRadioss~\citep{altair2026openradioss}, with the maximum Von Mises stress during deformation used as the prediction target. Across these datasets, approximately 100 cases are used for training, with an additional 20--50 cases reserved for evaluation.

\begin{table*}[t]
\centering
\caption{
Comparison of relative $L_2$ errors across five engineering datasets.
Lower values are better.
Best results are shown in \textbf{bold}, and second-best results are
\underline{underlined}.
}
\label{tab:main_results}

\vspace{2pt}
\small
\setlength{\tabcolsep}{4pt}
\renewcommand{\arraystretch}{1.06}

\begin{tabular}{lccccccc}
\toprule
\multirow{2}{*}{method}
& \multirow{2}{*}{AirCraft}
& \multirow{2}{*}{NASA--CRM}
& \multirow{2}{*}{Car--Crash}
& \multicolumn{2}{c}{DTCHull}
& \multicolumn{2}{c}{DrivAerML} \\
\cmidrule(lr){5-6}
\cmidrule(lr){7-8}
& & & & volume & surface & volume & surface \\
\midrule

\rowcolor{gray!8}
\multicolumn{8}{l}{\textit{Neural Operators}} \\
\addlinespace[4pt]
F-FNO    & 0.6058 & 0.9416 & 0.4762 & 0.6335 & 0.8988 & 0.6757 & 0.7136 \\
Geo-FNO  & 0.6044 & 0.6037 & 0.3280 & 0.1911 & 0.3605 & 0.3952 & 0.4600 \\
LSM      & 0.6055 & 0.4693 & 0.3799 & 0.2032 & 0.3762 & 0.4549 & 0.4976 \\
GINO     & 0.1886 & 0.3580 & 0.3337 & 0.2173 & 0.4014 & 0.5306 & 0.5787 \\
LaMO     & 0.3147 & 0.0961 & 0.2087 & 0.1749 & 0.3094 & 0.2328 & 0.2869 \\
EqGINO & 0.1772 & 0.3524 & 0.2999 & 0.2428 & 0.4226 & 0.5266 & 0.5798 \\

\midrule
\rowcolor{gray!8}
\multicolumn{8}{l}{\textit{Transformer-Based Operators}} \\
\addlinespace[4pt]
Galerkin   & 0.5945 & 0.7634 & 0.5561 & 0.6429 & 0.9276 & 0.6094 & 0.6345 \\
GNOT       & 0.2998 & 0.0922 & 0.1867 & 0.1680 & 0.2929 & 0.3622 & 0.4054 \\
LNO        & 0.5945 & 0.9961 & 0.5260 & 0.6429 & 0.9276 & 0.7652 & 0.7644 \\
ONO        & 0.6937 & 0.9972 & 0.7103 & 0.6450 & 0.9275 & 0.7664 & 0.7634 \\
GeoTransolver & 0.0568 & 0.0993 & 0.2196 & 0.2141 & 0.3400 & 0.4330 & 0.4981 \\
CoEvol-NO  & 0.1625 & 0.5394 & 0.2035 & 0.1338 & 0.2539 & 0.2387 & 0.2916 \\

\midrule
\rowcolor{gray!8}
\multicolumn{8}{l}{\textit{Operators with \ours}} \\
\addlinespace[4pt]
OFormer
& 0.5867 & 0.7088 & 0.3860 & 0.4786 & 0.6934 & 0.5282 & 0.5644 \\
\rowcolor{blue!8}
\quad \textbf{+\ours}
& 0.2408 & 0.5259 & 0.3760 & 0.4276 & 0.6892 & 0.5263 & 0.5586 \\

\midrule

GeoPT
& 0.1097 & 0.0867 & 0.1776 & \underline{0.1037} & \underline{0.2279} & \underline{0.1732} & \underline{0.2119} \\
\rowcolor{blue!8}
\quad \textbf{+\ours}
& \underline{0.0465} & \textbf{0.0807} & \underline{0.1756} & \textbf{0.1028} & \textbf{0.2205} & \textbf{0.1713} & \textbf{0.1926} \\

\midrule

Transolver++
& 0.1020 & 0.0961 & 0.1872 & 0.1361 & 0.2598 & 0.2782 & 0.3256 \\
\rowcolor{blue!8}
\quad \textbf{+\ours}
& 0.0567 & 0.0890 & 0.1843 & 0.1240 & 0.2604 & 0.2618 & 0.3112 \\

\midrule

Transolver
& 0.1432 & 0.1015 & 0.1886 & 0.1251 & 0.2540 & 0.2665 & 0.3202 \\
\rowcolor{blue!8}
\quad \textbf{+\ours}
& 0.0955 & 0.0898 & \textbf{0.1715} & 0.1206 & 0.2418 & 0.2262 & 0.2706 \\

\midrule

LinearNO
& 0.0698 & 0.0974 & 0.1896 & 0.1204 & 0.2488 & 0.2306 & 0.2811 \\
\rowcolor{blue!8}
\quad \textbf{+\ours}
& \textbf{0.0454} & \underline{0.0864} & 0.1828 & 0.1156 & 0.2467 & 0.2027 & 0.2586 \\

\bottomrule
\end{tabular}

\end{table*}

\textbf{Baselines.} We compare \ours with neural operators spanning spectral, latent-space, attention-based, and recent geometry-aware designs. The spectral and latent-space baselines include F-FNO~\citep{tran2023factorized}, Geo-FNO~\citep{li2023geofno}, LSM~\citep{wu2023LSM}, GINO~\citep{li2023GINO}, and LaMO~\citep{tiwari2025lamo}, covering factorized Fourier operators, geometry-aware coordinate transformation, latent spectral modeling, graph-based processing of irregular domains, and state-space operator learning. We further include Galerkin Transformer~\citep{cao2021GALERKIN}, GNOT~\citep{hao2023gnot}, LNO~\citep{wang2024LNO}, ONO~\citep{xiao2023ono}, and CoEvol-NO~\citep{zeng2026coevol} to cover attention-based and recent neural operator architectures. To examine whether our alignment strategy can be applied across different operator designs, we additionally integrate \ours with OFormer~\citep{li2022oformer}, GeoPT~\citep{wu2026geopt}, Transolver++~\citep{luo2025transolverplus}, Transolver~\citep{wu2024transolver}, and LinearNO~\citep{hu2026linearNO}, and compare each variant with its corresponding original backbone under the same training setting.

\begin{figure}[ht]
\centering

\begin{minipage}[t]{0.485\linewidth}
\centering
\subcaptionbox{Aircraft (Transolver)\label{fig:aircraft_transolver}}{
    \includegraphics[width=\linewidth]{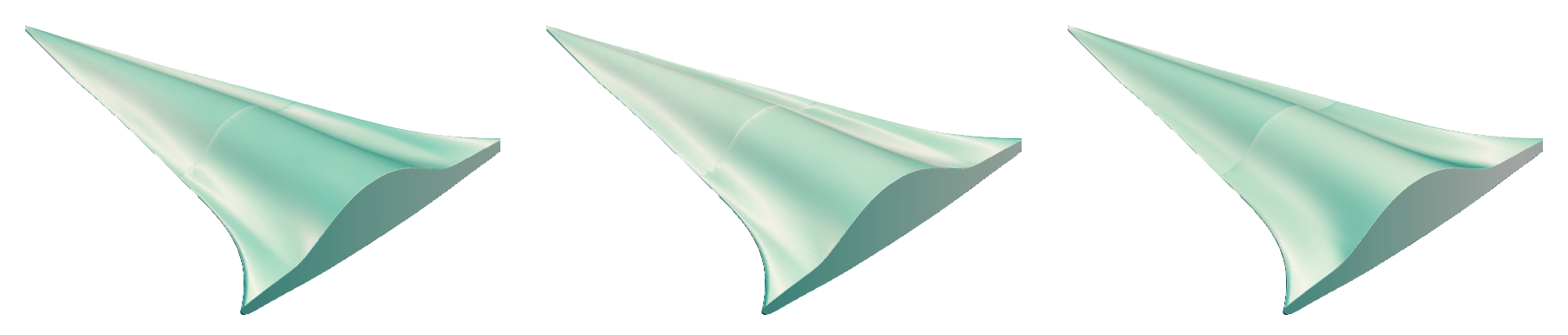}
}

\vspace{2pt}

\subcaptionbox{Aircraft (Transolver + \ours)\label{fig:aircraft_transolver_gear}}{
    \includegraphics[width=\linewidth]{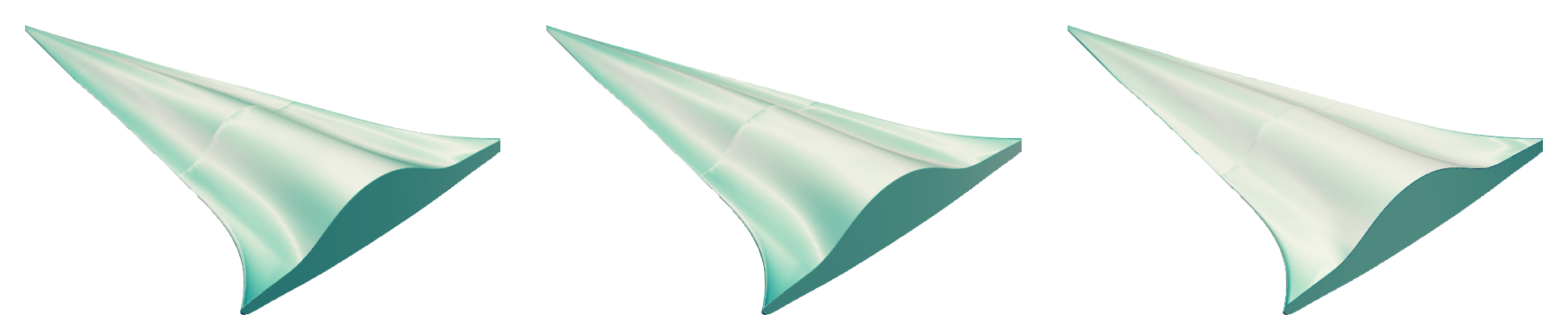}
}
\end{minipage}
\hfill
\begin{minipage}[t]{0.485\linewidth}
\centering
\subcaptionbox{Aircraft (Transolver++)\label{fig:aircraft_transolverplus}}{
    \includegraphics[width=\linewidth]{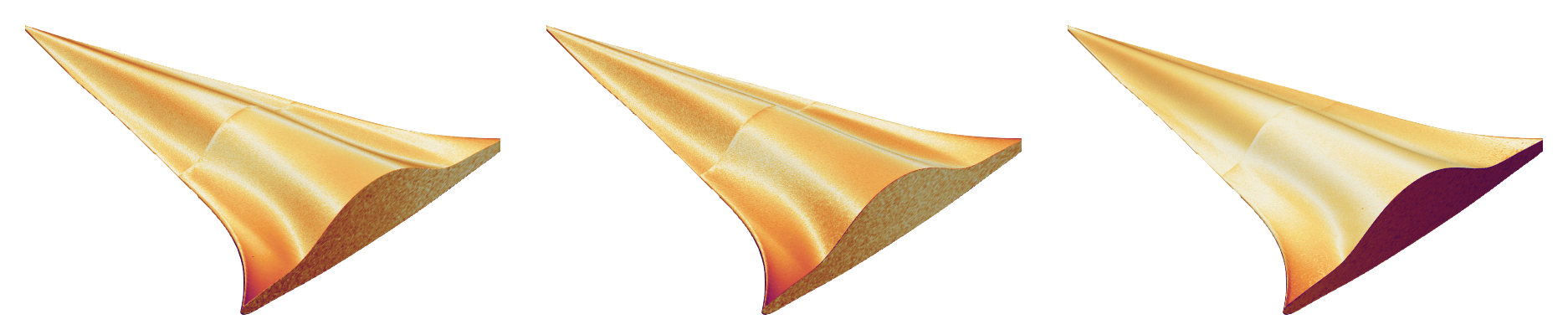}
}

\vspace{2pt}

\subcaptionbox{Aircraft (Transolver++ + \ours)\label{fig:aircraft_transolverplus_gear}}{
    \includegraphics[width=\linewidth]{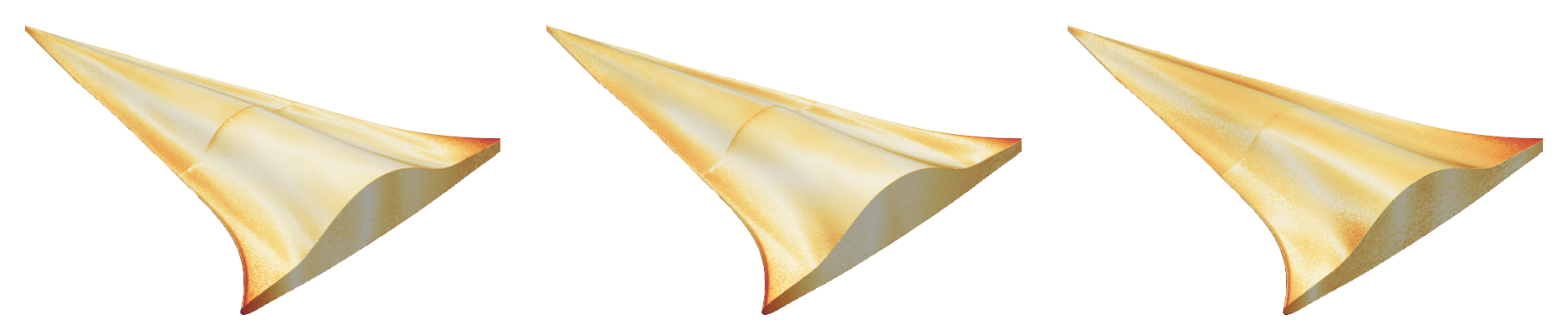}
}
\end{minipage}

\vspace{5pt}

\begin{minipage}[t]{0.485\linewidth}
\centering
\subcaptionbox{NASA-CRM (LinearNO)\label{fig:nasa_linearno}}{
    \includegraphics[width=\linewidth]{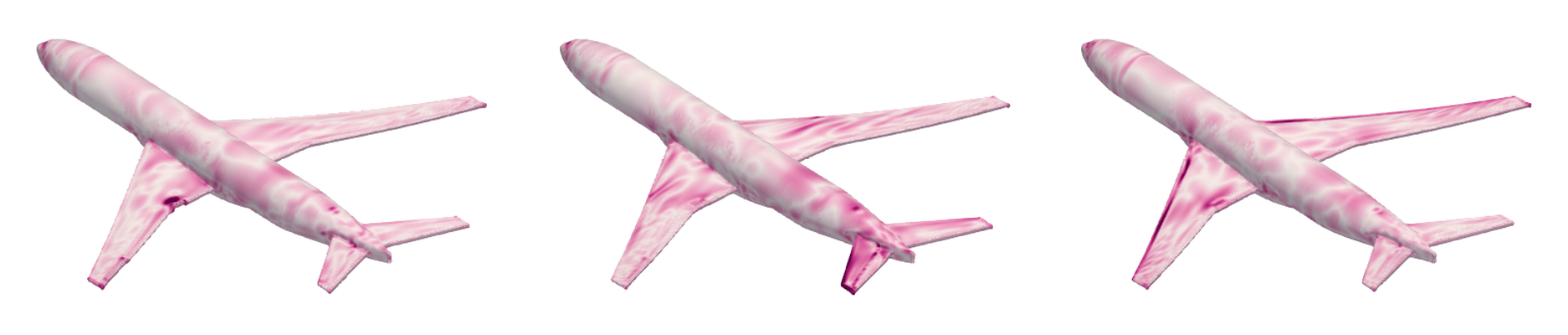}
}

\vspace{2pt}

\subcaptionbox{NASA-CRM (LinearNO + \ours)\label{fig:nasa_linearno_gear}}{
    \includegraphics[width=\linewidth]{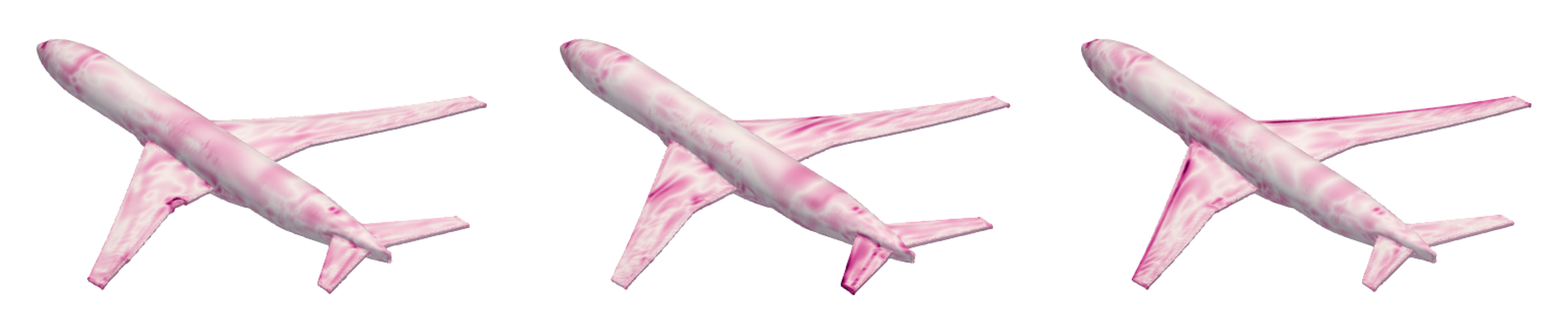}
}
\end{minipage}
\hfill
\begin{minipage}[t]{0.485\linewidth}
\centering
\subcaptionbox{DTCHull (GeoPT)\label{fig:dtchull_geopt}}{
    \includegraphics[width=\linewidth]{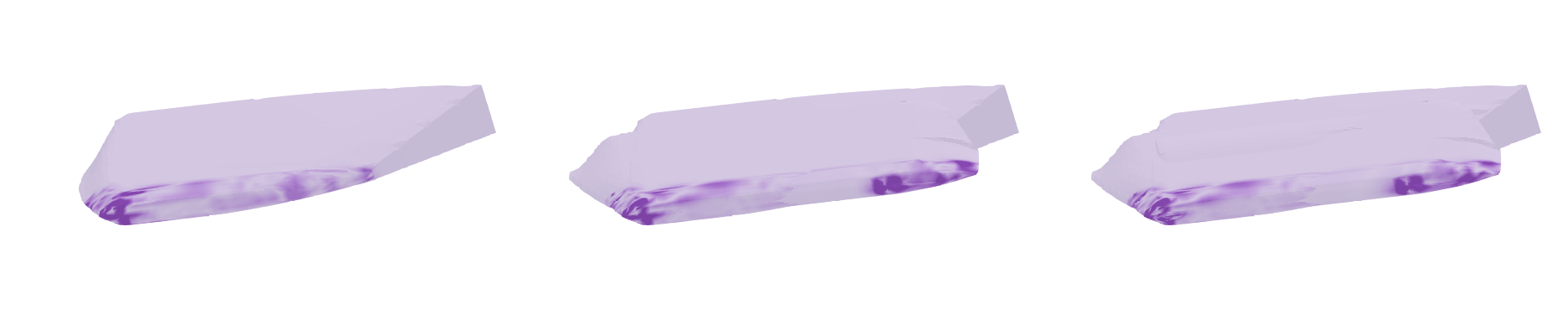}
}

\vspace{2pt}

\subcaptionbox{DTCHull (GeoPT + \ours)\label{fig:dtchull_geopt_gear}}{
    \includegraphics[width=\linewidth]{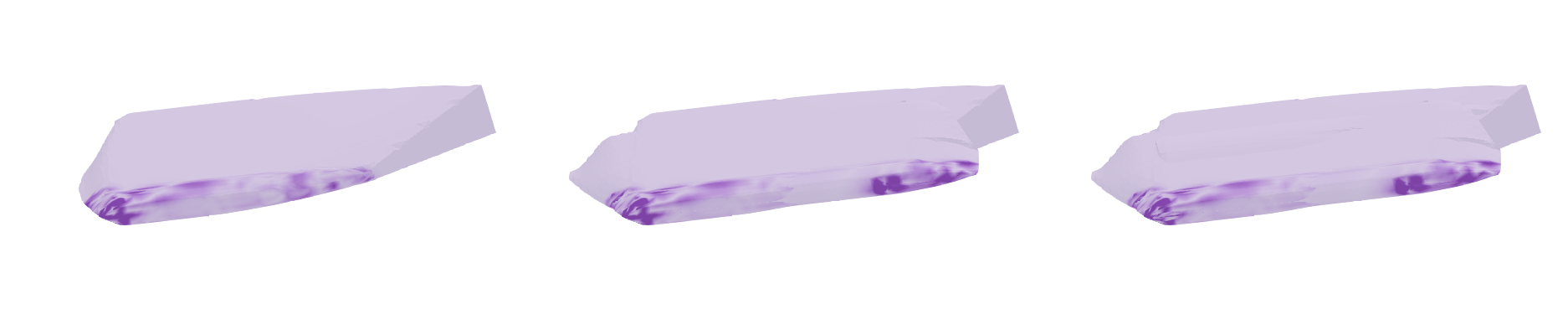}
}
\end{minipage}

\vspace{5pt}

\begin{minipage}[t]{0.485\linewidth}
\centering
\subcaptionbox{DrivAerML (Transolver)\label{fig:drivaerml_transolver}}{
    \includegraphics[width=\linewidth]{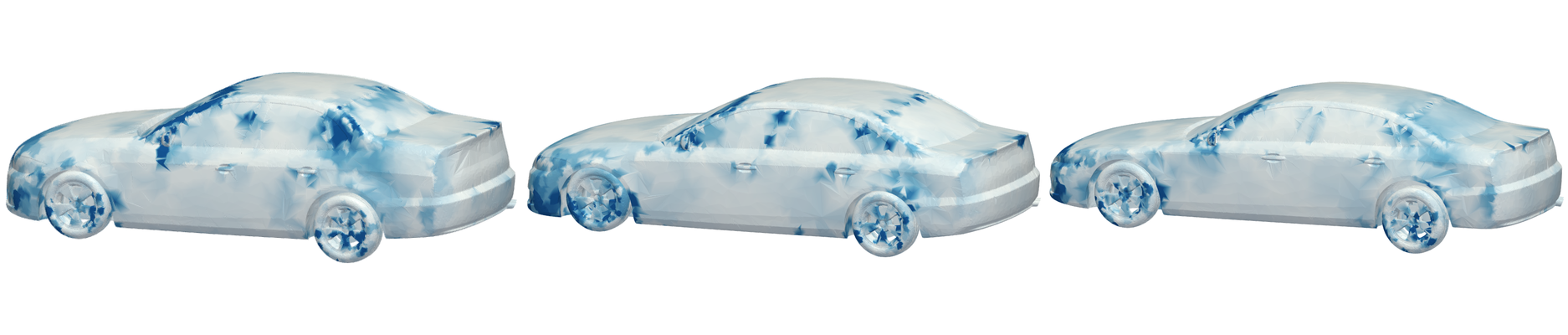}
}

\vspace{2pt}

\subcaptionbox{DrivAerML (Transolver + \ours)\label{fig:drivaerml_transolver_gear}}{
    \includegraphics[width=\linewidth]{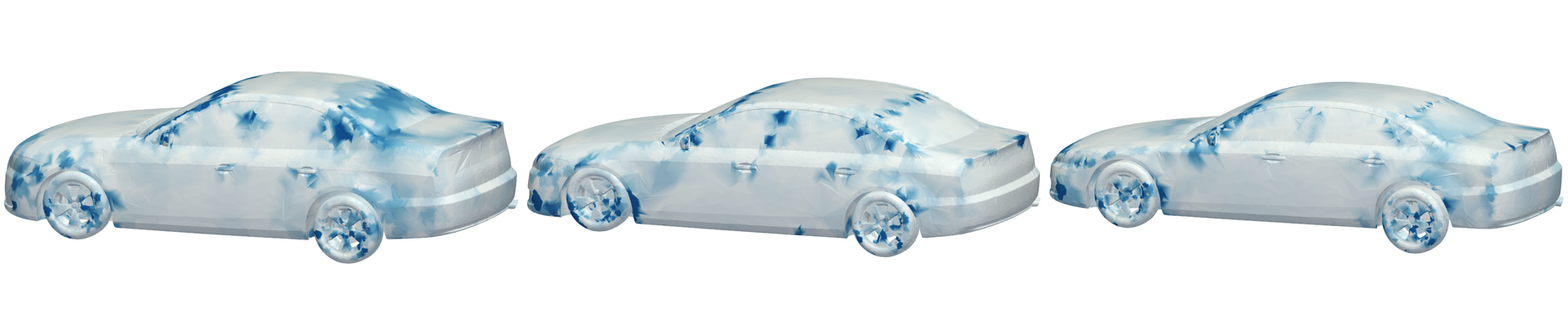}
}
\end{minipage}
\hfill
\begin{minipage}[t]{0.485\linewidth}
\centering
\subcaptionbox{DrivAerML (LinearNO)\label{fig:drivaerml_linearno}}{
    \includegraphics[width=\linewidth]{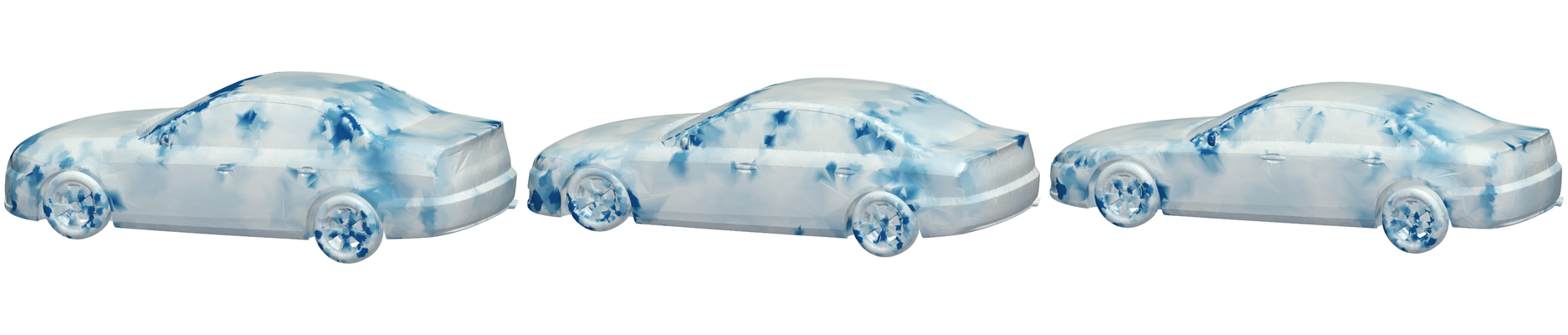}
}

\vspace{2pt}

\subcaptionbox{DrivAerML (LinearNO + \ours)\label{fig:drivaerml_linearno_gear}}{
    \includegraphics[width=\linewidth]{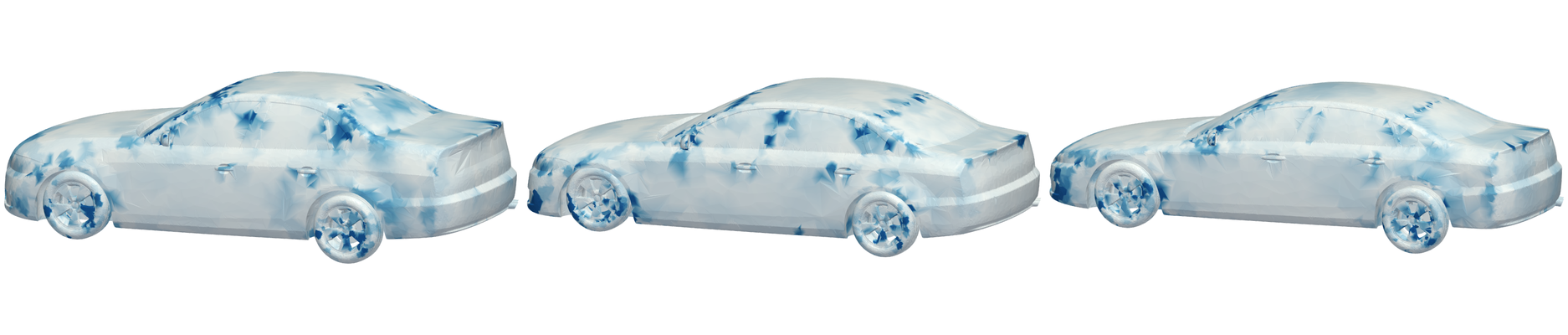}
}
\end{minipage}

\caption{Qualitative comparison of prediction errors across different datasets and neural operator backbones. For each backbone, the baseline model is shown above its \ours-enhanced counterpart. The three columns correspond to matched test cases in the same left-to-right order; each baseline–\ours pair uses identical samples, geometries, conditions, and viewpoints.}
\label{fig:qualitative_error}
\end{figure}

\subsection{Main Results}

We evaluate the effectiveness of \ours across different simulation datasets and neural operator backbones through quantitative and qualitative comparisons. These evaluations examine its impact on prediction accuracy and spatial error distributions.

\textbf{Quantitative comparison.} Table~\ref{tab:main_results} reports the relative $L_2$ errors across different simulation datasets and neural operator backbones. We apply \ours to several typical and recent operators that expose point-wise intermediate representations, covering different architectural designs while satisfying the basic requirement of our alignment framework. Across these backbones, \ours improves the corresponding model in nearly all paired evaluations. For example, the error of Transolver on AirCraft decreases from $0.1432$ to $0.0955$, while LinearNO improves from $0.0974$ to $0.0864$ on NASA-CRM; similar gains are observed for both volume and surface prediction on DrivAerML. These results suggest that the proposed alignment is not tied to a particular operator design and can provide complementary geometric supervision across different point-wise neural operators. Additional quantitative results are provided in Appendix~\ref{app:additional_quantitative}.

\textbf{Qualitative comparison.} Figure~\ref{fig:qualitative_error} compares prediction errors before and after applying \ours on several test cases. Across the examples, the enhanced models generally exhibit weaker localized error regions than their original backbones, while the overall spatial distribution of the predictions remains similar. The reduction is noticeable in regions where the baseline produces relatively concentrated errors, suggesting that geometric alignment helps the learned representation better resolve locally difficult structures. These observations are consistent with the quantitative improvements in Table~\ref{tab:main_results} and provide further evidence that the proposed training-time guidance can improve prediction quality without altering the underlying operator.

\cite{}
\subsection{Scaling and Convergence Analysis}

\begin{figure*}[h]
\centering
\begin{subfigure}[t]{0.31\textwidth}
\centering
\includegraphics[width=\linewidth]{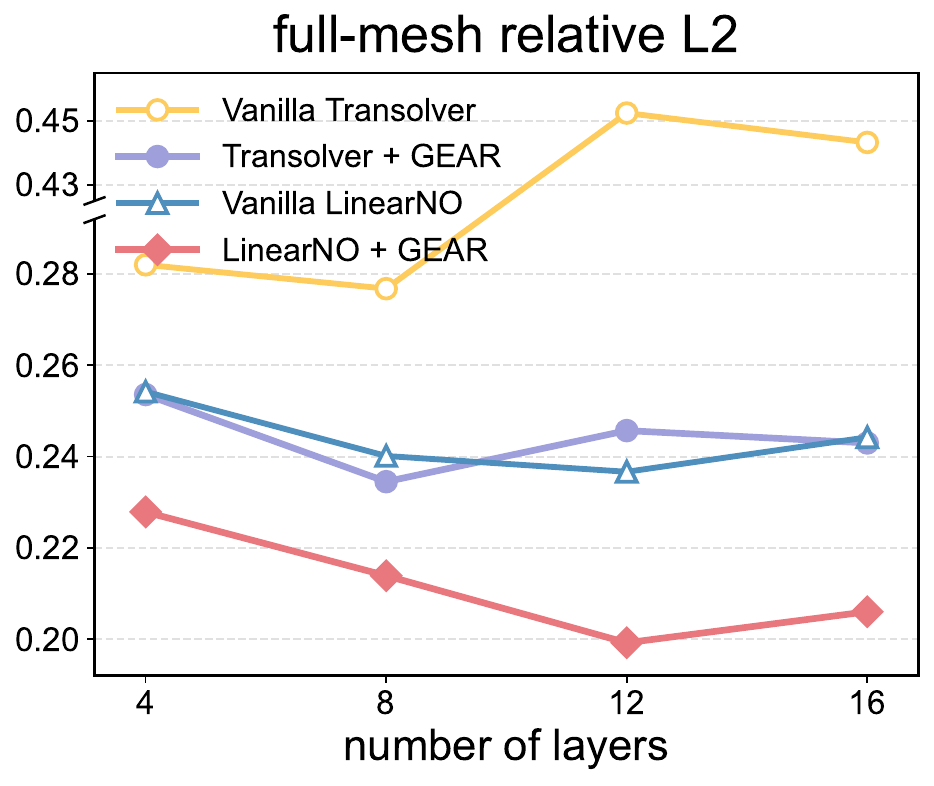}
\caption{Depth scaling.}
\label{fig:depth_scaling}
\end{subfigure}
\hfill
\begin{subfigure}[t]{0.31\textwidth}
\centering
\includegraphics[width=\linewidth]{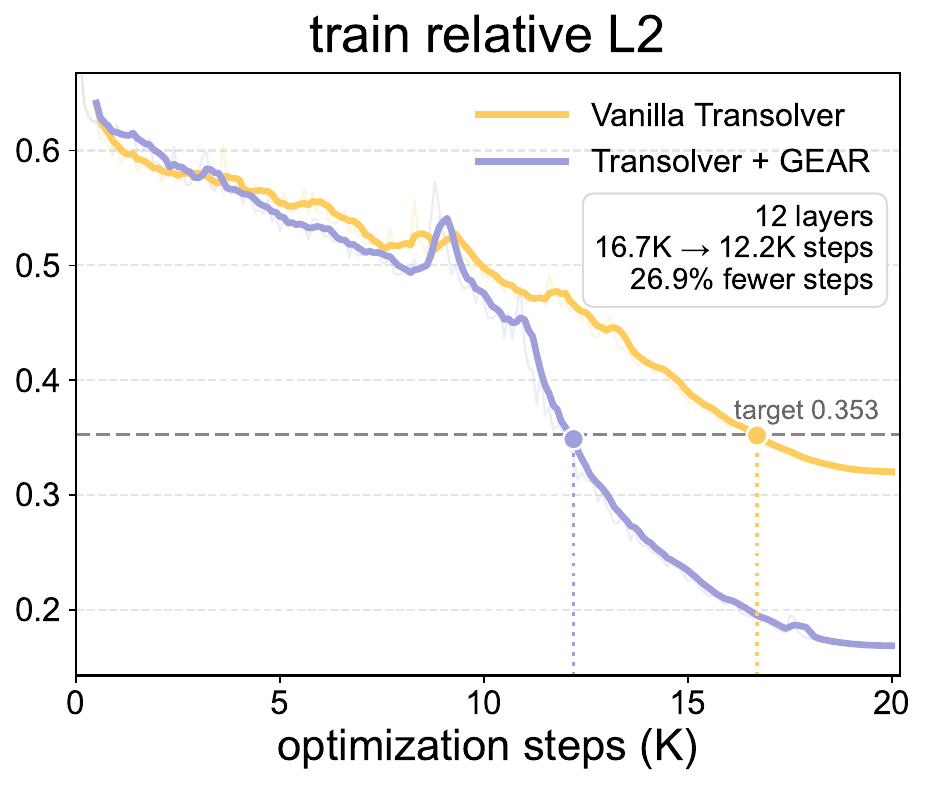}
\caption{Transolver convergence.}
\label{fig:transolver_convergence}
\end{subfigure}
\hfill
\begin{subfigure}[t]{0.31\textwidth}
\centering
\includegraphics[width=\linewidth]{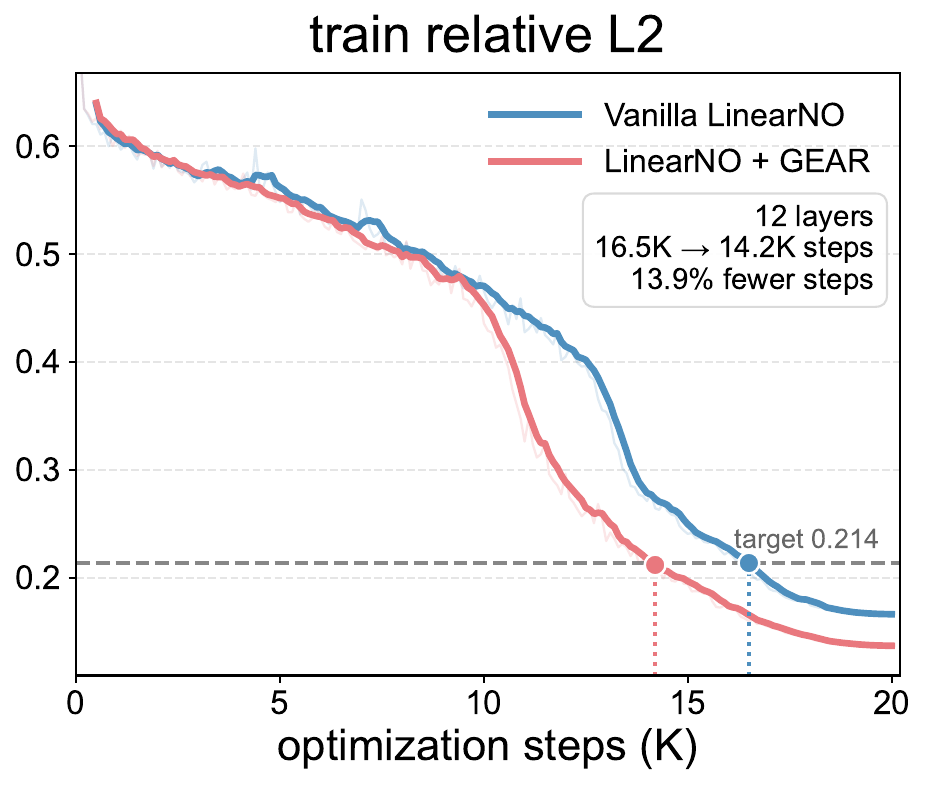}
\caption{LinearNO convergence.}
\label{fig:linearno_convergence}
\end{subfigure}

\caption{Depth scaling and optimization convergence on DrivAerML. (a) Full-mesh relative $L_2$ error across different network depths. (b--c) Training convergence of 12-layer Transolver and LinearNO under a matched-loss criterion. \ours reaches the corresponding target errors with 26.9\% and 13.9\% fewer optimization steps, respectively.}
\label{fig:scaling_and_convergence}
\end{figure*}

\textbf{Depth scaling.} We examine whether the effectiveness of \ours depends on model depth. Across all tested configurations, geometric alignment consistently improves the corresponding backbone despite the non-monotonic effect of increasing depth itself (Fig.~\ref{fig:depth_scaling}). This indicates that the gain is not specific to a particular depth, but remains complementary across different model capacities.

\textbf{Optimization convergence.} We further ask whether the benefit appears only at the final checkpoint or also during optimization. Under the matched-loss criterion, \ours requires 26.9\% fewer steps for Transolver and 13.9\% fewer steps for LinearNO (Figs.~\ref{fig:transolver_convergence}--\ref{fig:linearno_convergence}). The separation emerging later in training suggests that the benefit accumulates through representation learning, with its magnitude varying across backbones. Since \ours introduces additional per-step computation, reduced optimization steps do not necessarily translate into lower wall-clock cost; we provide a detailed timing analysis in Appendix~\ref{sec:appendix_convergence_cost}.

\subsection{Ablation Study}

In this subsection, we further analyze how geometric information is incorporated into \ours through a series of ablation studies. In particular, we examine where geometric alignment is applied within the operator and how long geometric guidance should remain active during training.

\begin{figure*}[t]
\centering

\begin{minipage}[t]{0.36\textwidth}
\vspace{0pt}
\centering
\captionof{table}{Ablation of geometry-guidance schedules, comparing persistent, fixed-duration, and adaptive guidance. Full-mesh relative $L_2$ is reported; lower is better.}
\label{tab:gear_guidance_schedule}
\vspace{3pt}
\footnotesize
\setlength{\tabcolsep}{2.5pt}
\renewcommand{\arraystretch}{1.3}
\resizebox{\linewidth}{!}{
\begin{tabular}{lccc}
\toprule
method & schedule & DrivAerML & Car--Crash \\
\midrule
Vanilla & None & 0.2768 & 0.1887 \\
\ours-Persistent & All epochs & 0.4033 & 0.1886 \\
\rowcolor{gray!8}
\ours-Fixed & First $40\%$ & \underline{0.2720} & \underline{0.1849} \\
\rowcolor{gray!8}
\ours-Adaptive & Learned & \textbf{0.2718} & \textbf{0.1715} \\
\bottomrule
\end{tabular}
}
\end{minipage}%
\hfill%
\begin{minipage}[t]{0.35\textwidth}
\vspace{0pt}
\centering
\includegraphics[width=\linewidth]{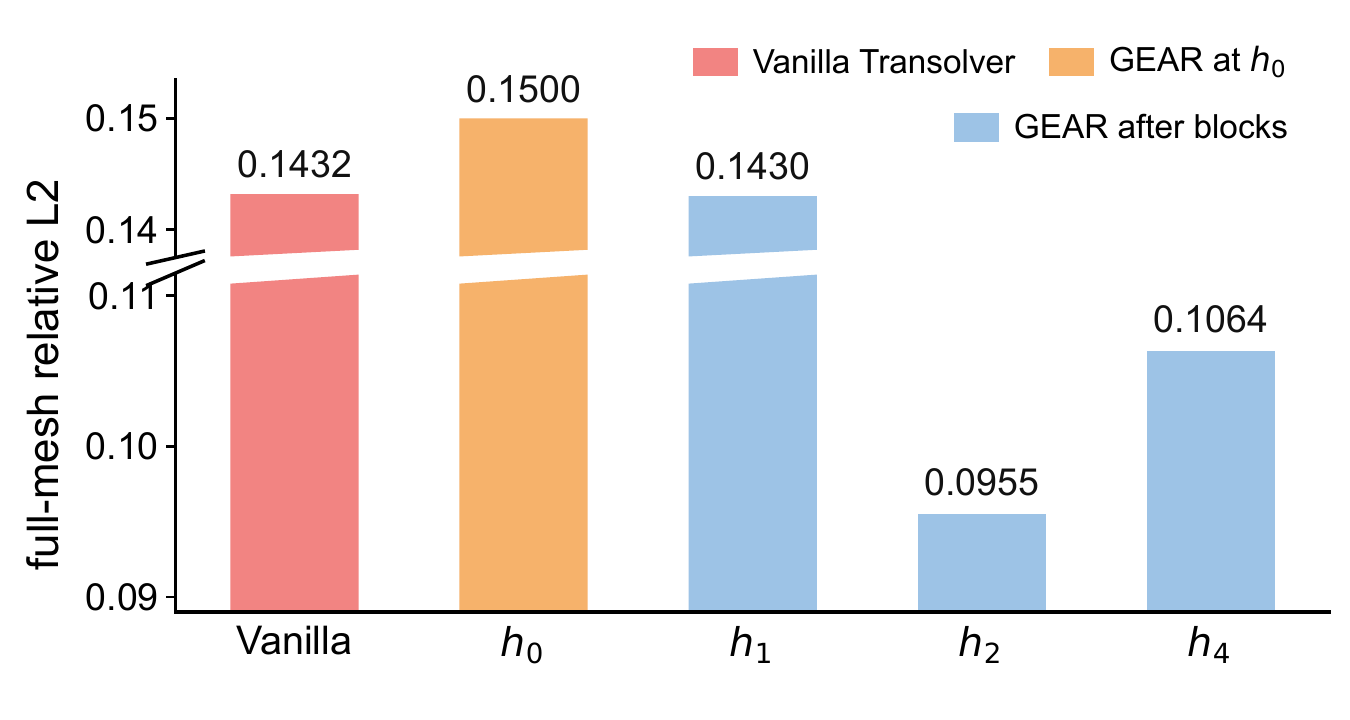}
\captionof{figure}{Effect of alignment position on AirCraft using the 8-layer Transolver backbone.}
\label{fig:alignment_position}
\end{minipage}%
\hfill%
\begin{minipage}[t]{0.25\textwidth}
\vspace{0pt}
\centering
\includegraphics[width=\linewidth]{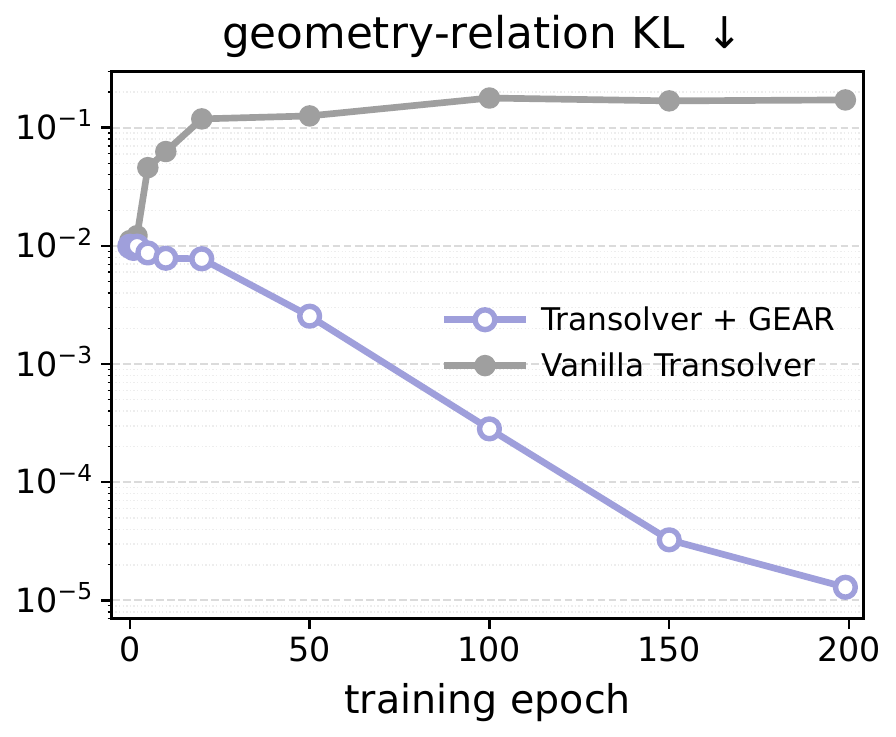}
\captionof{figure}{Geometry relation alignment.}
\label{fig:geometry_relation_kl}
\end{minipage}

\end{figure*}

\textbf{Guidance schedule.} Persistent geometric alignment is not consistently beneficial, degrading DrivAerML while offering little gain on Car--Crash. Restricting guidance to early training avoids this issue, while adaptive withdrawal performs best on both tasks, as shown in Table~\ref{tab:gear_guidance_schedule}. This supports treating geometry as a transient signal whose useful duration varies across settings.

\textbf{Alignment position.} As shown in Figure~\ref{fig:alignment_position}, alignment is most effective at an intermediate representation: $h_0$ provides no gain, $h_2$ reduces the relative $L_2$ error from $0.1432$ to $0.0955$ on AirCraft, while deeper $h_4$ alignment is less effective. This suggests that geometric guidance is most useful after initial physical features emerge but before deeper transformations, consistent with prior findings on intermediate representation guidance and geometry forgetting~\citep{wang2026haste,xia2026forgetting}.

\textbf{Geometry-relation alignment.} We track how learned representation relations evolve relative to the geometric target during training in Figure~\ref{fig:geometry_relation_kl}. Without explicit alignment, the KL divergence increases on NASA--CRM, suggesting that task optimization alone does not preserve geometric relations. In contrast, \ours progressively reduces the discrepancy by several orders of magnitude, indicating that geometric structure is increasingly reflected in the learned representation.

\begin{table*}[t]
\centering
\caption{Comparison of geometry conditioning and alignment strategies on DrivAerML.}
\label{tab:drivaerml_geometry}
\small
\setlength{\tabcolsep}{8pt}
\renewcommand{\arraystretch}{1.04}

\begin{tabular}{@{}lllr@{}}
\toprule
Method & Geometry source & Utilization & Rel. $L_2$ $\downarrow$ \\
\midrule

Vanilla Transolver & --- & --- & 0.2768 \\
GeoTransolver & Geometry encoder & Cross-attention & 0.4447 \\
CoEvol-NO & Native geometry branch & Native coupling & 0.2490 \\

\midrule
\rowcolor{gray!8}
\multicolumn{4}{l}{\textit{Geometry encoder}$^\ddagger$} \\
Transolver + Add & GeoTransolver encoder & Addition & 0.2964 \\
Transolver + Concat & GeoTransolver encoder & Concatenation & 0.3390 \\
Transolver + FiLM & GeoTransolver encoder & FiLM & 0.3264 \\
\rowcolor{gray!8}
\ours, encoder target & GeoTransolver encoder & Relational alignment & \underline{0.2399} \\

\midrule
\rowcolor{gray!8}
\multicolumn{4}{l}{\textit{Explicit geometric relations}} \\
Transolver + Add$^\dagger$ & Geometric relation features & Addition & 0.3186 \\
Transolver + Concat$^\dagger$ & Geometric relation features & Concatenation & 0.4352 \\
Transolver + FiLM$^\dagger$ & Geometric relation features & FiLM & 0.3128 \\
\rowcolor{gray!8}
\ours & Explicit geometry relations & Relational alignment & \textbf{0.2345} \\

\bottomrule
\end{tabular}

\smallskip
\begin{minipage}{0.82\textwidth}
\footnotesize
$^\ddagger$Uses a frozen geometry encoder from a separately pretrained GeoTransolver~\citep{adams2025geotransolver}. $^\dagger$Injection explicit geometry relations~\citep{xia2026forgetting}.
\end{minipage}
\end{table*}

\textbf{Geometry interaction strategies.} Table~\ref{tab:drivaerml_geometry} compares different ways of interacting geometry with latent physical representations. Transolver updates the representation layer by layer without an explicit geometry branch; GeoTransolver introduces a geometry encoder and repeatedly queries encoded geometry through cross-attention, while CoEvol-NO~\citep{zeng2026coevol} jointly optimizes geometric and task representations. Building on these designs, we further control the geometry source and compare direct feature injection with relational alignment.
We use a larger gradient budget of $\rho=0.16$ to evaluate geometry utilization strategies under stronger geometric guidance, while the guidance-schedule ablation uses a lower budget to examine different guidance mechanisms.
Across both encoder-based geometry and explicit geometric relations, direct injection is less reliable, whereas relational alignment yields more consistent improvements. This suggests that the benefit of geometric priors depends not only on what information is provided, but also on how it is used to shape the learned representation.

\subsection{Additional Analysis}

We further investigate the effectiveness of \ours under different training data sizes and training durations. All of the analyses are conducted on the DrivAerML dataset.

\begin{figure}[t]
\centering

\sbox{\drivaerScalingPlot}{%
    \includegraphics[width=0.40\linewidth]{%
        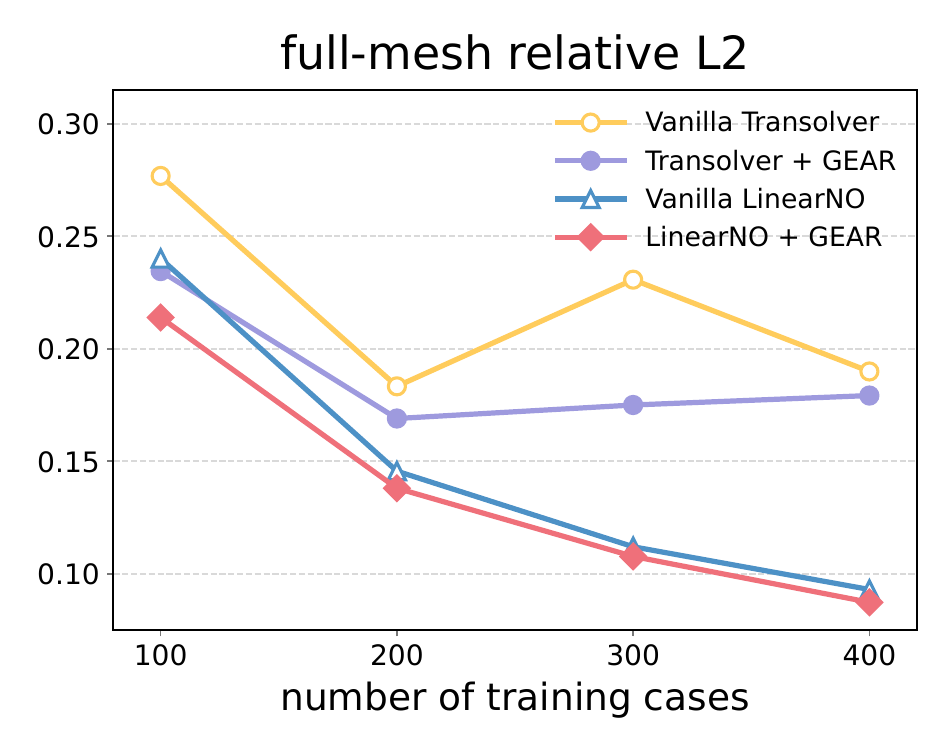}%
}
\setlength{\drivaerPanelHeight}{%
    \dimexpr
    \ht\drivaerScalingPlot+\dp\drivaerScalingPlot
    \relax
}

\noindent
\begin{minipage}[t][\drivaerPanelHeight][t]{0.40\linewidth}
    \vspace{0pt}
    \centering
    \usebox{\drivaerScalingPlot}
\end{minipage}%
\hspace{0.015\linewidth}%
\begin{minipage}[t][\drivaerPanelHeight][t]{0.585\linewidth}
    \vspace{0pt}
    \centering
    \footnotesize
    \setlength{\tabcolsep}{3pt}
    \renewcommand{\arraystretch}{1.00}

    \begin{tabular*}{\linewidth}{
        @{\extracolsep{\fill}}rcccc@{}
    }
        \toprule
        & \multicolumn{2}{c}{Transolver}
        & \multicolumn{2}{c}{LinearNO} \\
        \cmidrule(lr){2-3}
        \cmidrule(lr){4-5}
        epochs & vanilla & +GEAR & vanilla & +GEAR \\
        \midrule

        \rowcolor{gray!8}[0pt][0pt]
        \multicolumn{5}{@{}l@{}}{
            \textit{(a) continued training}
        } \\
        200 & 0.2768 & \textbf{0.2345}
            & 0.2401 & \textbf{0.2139} \\
        400 & 0.2431 & \textbf{0.2192}
            & 0.1982 & \textbf{0.1932} \\
        600 & 0.2465 & \textbf{0.2177}
            & 0.1905 & \textbf{0.1889} \\

        \midrule
        \rowcolor{gray!8}[0pt][0pt]
        \multicolumn{5}{@{}l@{}}{
            \textit{(b) training from scratch}
        } \\
        200 & 0.4481 & \textbf{0.2901}
            & 0.3792 & \textbf{0.2928} \\
        400 & 0.2224 & \textbf{0.1926}
            & 0.1679 & \textbf{0.1595} \\
        600 & 0.1833 & \textbf{0.1705}
            & 0.1466 & \textbf{0.1368} \\
        \bottomrule
    \end{tabular*}
\end{minipage}
\par\nointerlineskip

\noindent
\begin{minipage}[t]{0.40\linewidth}
    \vspace{0pt}
    \captionsetup{position=bottom,skip=6pt}
    \captionof{figure}{
    Results of training data scaling on the DrivAerML dataset.
}
    \label{fig:drivaerml_data_scaling}
\end{minipage}%
\hspace{0.015\linewidth}%
\begin{minipage}[t]{0.585\linewidth}
    \vspace{0pt}
    \captionsetup{position=bottom,skip=6pt}
    \captionof{table}{
    Results of training step scaling on the DrivAerML dataset.
Relative $L_2$ errors across different training durations and configurations are reported.
}
    \label{tab:drivaerml_long_training}
\end{minipage}

\end{figure}

\textbf{Effect of training data size.}
Following the simulation experimental benchmark~\cite{wu2026geopt}, our original experiments use the same training configurations. To examine whether the improvements of \ours extend beyond this setting, we increase the training set size while keeping the test set fixed. As shown in Figure~\ref{fig:drivaerml_data_scaling}, \ours consistently outperforms both Transolver and LinearNO across all evaluated data sizes. Even with 400 training cases, \ours reduces the relative $L_2$ error from 0.1899 to 0.1792 for Transolver and from 0.0930 to 0.0873 for LinearNO. Although the magnitude of improvement varies with training set size and backbone, these results suggest that the benefits of geometric alignment are not limited to the original settings.

\textbf{Effect of training duration.}
To examine whether the improvements of \ours persist with longer training, we extend the original 200-epoch setting to 400 and 600 epochs using both continued training and training from scratch. As shown in Table~\ref{tab:drivaerml_long_training}, \ours maintains lower prediction errors in nearly all available comparisons. Notably, when trained from scratch for 600 epochs, Transolver with \ours still reduces the relative $L_2$ error from 0.1833 to 0.1705, indicating that the improvement is not simply due to insufficient training of the baseline. Although the performance gap becomes smaller for LinearNO under longer training, the overall results suggest that geometric alignment provides benefits beyond accelerating early-stage optimization.

\subsection{Discussion}

Geometric priors can guide intermediate representations without being tied to a specific geometry encoding or injection mechanism, allowing alignment target to adapt across tasks; more informative geometric representations can also provide stronger supervision and potentially yield larger gains through alignment. Together with gradual withdrawal, this supports viewing geometry as a flexible and transient training scaffold rather than a permanent architectural component. A current limitation is additional training-time computation and hyperparameters introduced by relation construction and adaptive guidance, while choice of geometric cues may still require adaptation.

\section{Conclusion}

We presented \ours, a lightweight framework that uses geometric relations as a training-time prior to align intermediate neural operator representations without modifying the underlying architecture. By filtering conflicting geometric guidance and adaptively reducing its influence during training, \ours improves prediction across different backbones while preserving their original designs. Future work will explore more adaptive geometric relation construction to reduce reliance on hand-designed geometric cues, as well as more efficient alignment strategies to reduce training overhead.

\section*{Acknowledgments}

This work was supported by the National Natural Science Foundation of China (Grant Nos. 62672533 and 62372484) and the Guangdong Province Key Laboratory of Computational Science at Sun Yat-sen University (2026B1212170047).

\section*{AI Use Statement}

Large language models (LLMs) were employed solely for auxiliary purposes, including language polishing, assistance with code implementation and debugging, and support for experiment evaluation. They were not used to determine the research questions, methodological design, or scientific conclusions of this work. All AI-assisted outputs were reviewed and verified by the authors, who take full responsibility for the final content.

\bibliography{references}
\bibliographystyle{iclr2027_conference}

\clearpage
\appendix
\startcontents[appendix]

\hypertarget{appendix-toc}{}
\section*{Contents of Appendix}
\printcontents[appendix]{}{1}[3]{}

\clearpage
\pagestyle{appendixnav}

\section{Implementation Details}
\label{appendix:details}

All experiments are implemented in PyTorch and conducted on NVIDIA A100 GPUs. Unless otherwise specified, models are trained for 200 epochs with a batch size of 1 using AdamW. The initial learning rate is set to $10^{-3}$ and scheduled using OneCycleLR with a warm-up ratio of 0.3. We use a weight decay of $10^{-5}$. For Transformer-based models, we use eight layers, a hidden dimension of 256, eight attention heads, 32 physical-state slices, an MLP expansion ratio of 2, GELU activations, and zero dropout. For GEAR, local geometric relations are constructed using voxel resolutions of $\{4,8\}$. We perform validation after each epoch and evaluate the final checkpoint on the full-resolution test meshes.

\textbf{Geometric relation construction.}
We construct local geometric relations at two voxel resolutions $r\in\{4,8\}$. For each resolution, points are grouped by voxel membership and directional information, followed by stable sorting. Local candidates are selected from adjacent positions in the resulting ordering, rather than through explicit nearest-neighbor search.

For each point pair $(i,j)$ in the candidate set, the geometric discrepancy is defined as
\begin{equation}
\begin{aligned}
D_{ij}^{G,(r)}
={}&r^2\|\widetilde{\mathbf x}_i-\widetilde{\mathbf x}_j\|_2^2\\
&+0.5m_{ij}^{n}(1-\widehat{\mathbf n}_i^\top\widehat{\mathbf n}_j)
+0.1(\bar d_i-\bar d_j)^2\\
&+0.25m_{ij}^{v}(1-\widehat{\mathbf v}_i^\top\widehat{\mathbf v}_j)
+0.1(\bar q_i-\bar q_j)^2.
\end{aligned}
\end{equation}
Here, $\widetilde{\mathbf x}_i$ denotes the spatial coordinates normalized independently along each dimension using the bounding box of the current simulation case. The quantity $d_i$ represents the distance to the boundary, while $\mathbf n_i$ describes the local geometric orientation, including surface normals or directions toward the boundary for volume points. The additional descriptors $\mathbf v_i$ and $q_i$ are obtained from the input features.

The scalar descriptors $\bar d_i$ and $\bar q_i$ are normalized by their corresponding per-case standard deviations, with a denominator floor of $10^{-4}$. The vectors $\widehat{\mathbf n}_i$ and $\widehat{\mathbf v}_i$ denote unit-normalized directions. The validity masks $m_{ij}^{n}$ and $m_{ij}^{v}$ activate the corresponding orientation terms only when both original vector norms exceed $0.25$.

The resulting discrepancies are normalized over each local candidate set through the softmax operation in Eq.~(2), producing the geometry-induced relation distributions used for representation alignment.

\subsection{Simulation Datasets}
\label{appendix:datasets}

We evaluate \ours on five 3D simulation datasets covering
aerodynamic, hydrodynamic, and structural impact problems.
Table~\ref{tab:dataset-settings} summarizes the dataset
configurations used in our experiments.

\begin{table*}[h]
\centering
\caption{
Summary of the simulation datasets used in our experiments.
\#Mesh denotes the number of points per case in the stored
point-cloud data, and \#Sampled denotes the number used during
training. Varied factors describe the geometry and operating
conditions across cases. Numbers in parentheses indicate the
output channel counts. AoA denotes angle of attack.
}
\label{tab:dataset-settings}
\setlength{\tabcolsep}{5pt}
\renewcommand{\arraystretch}{1.15}
\resizebox{\textwidth}{!}{
\begin{tabular}{llrrlrrl}
\toprule
Type & Dataset & \#Mesh & \#Sampled & Varied factors
& \#Train & \#Test & Output physics (channels) \\
\midrule
Aerodynamics
& DrivAerML
& $70$k & $70$k
& Geometry
& 100 & 20
& Mean pressure and velocity (4) \\

& NASA--CRM
& $\sim454$k & $50$k
& Geometry, Mach number, AoA
& 105 & 44
& Pressure coefficient (1) \\

& AirCraft
& $\sim332$k & $30$k
& Geometry, Mach number, AoA, sideslip
& 100 & 50
& Six aerodynamic components (6) \\
\midrule
Hydrodynamics
& DTCHull
& $229$--$247$k & $80$k
& Geometry, yaw angle
& 100 & 20
& Mean pressure and velocity (4) \\
\midrule
Structural impact
& Car--Crash
& $\sim1.10$M & $100$k
& Impact angle
& 100 & 30
& Maximum von Mises stress (1) \\
\bottomrule
\end{tabular}
}
\end{table*}

\noindent\textbf{DrivAerML.}
DrivAerML~\citep{ashton2024drivaerml} contains high-fidelity
automotive CFD simulations over varying vehicle geometries.
We use a processed subset of 120 cases, each containing
60,000 volume points and 10,000 surface points.
The four output channels are mean pressure and the three
mean velocity components. Operating conditions are fixed
across cases.

\medskip
\noindent\textbf{NASA--CRM.}
NASA--CRM~\citep{bekemeyer2025surrogate} covers aircraft
aerodynamics with variations in geometry, Mach number, and
angle of attack. The condition vector contains Mach number
and angle of attack, and the prediction target is the
point-wise pressure coefficient.

\medskip
\noindent\textbf{AirCraft.}
AirCraft~\citep{luo2025transolverplus} contains aircraft
aerodynamic simulations under varying geometries and
operating conditions. The condition vector consists of
Mach number, angle of attack, and sideslip angle.
Each point has six aerodynamic output components.

\medskip
\noindent\textbf{DTCHull.}
DTCHull~\citep{bagazinski2023shipgen} considers ship
hydrodynamics over parametrically generated hull geometries
and varying yaw angles. RANS simulations performed using
OpenFOAM~\citep{jasak2009openfoam} provide time-averaged
pressure and three velocity components.
The yaw angle serves as the operating condition.

\medskip
\noindent\textbf{Car--Crash.}
Car--Crash~\citep{wu2026geopt} contains structural impact
simulations generated using
OpenRadioss~\citep{altair2026openradioss}.
The impact angle serves as the condition, and the scalar
prediction target is the maximum von Mises stress attained
at each point during deformation.

\subsection{Baselines}
\label{appendix:baselines}

We compare \ours with neural operators covering spectral,
latent-space, attention-based, and geometry-aware architectures.
The comparison methods are summarized below.

\begin{itemize}
    \item \textbf{F-FNO}~\citep{tran2023factorized}
factorizes multidimensional Fourier operations into
axis-wise spectral transformations, reducing the cost
of spectral operator learning. 

\item \textbf{Geo-FNO}~\citep{li2023geofno}
learns a coordinate transformation that maps irregular
geometries into a computational domain suitable for
Fourier-based operator learning.

\item \textbf{LSM}~\citep{wu2023LSM}
performs spectral modeling in learned latent spaces,
combining multiscale representations with latent
spectral transformations.

    \item \textbf{GINO}~\citep{li2023GINO}
    uses graph neural operators to transfer information
    between irregular input geometries and a regular latent
    grid, where a Fourier neural operator models global
    interactions.

    \item \textbf{LaMO}~\citep{tiwari2025lamo}
    aggregates point-wise features into latent representations
    and models their interactions using state-space modules.
    We use its shared irregular-mesh variant.

    \item \textbf{Galerkin Transformer}~\citep{cao2021GALERKIN}
    approximates operator interactions through Galerkin-type
    attention without softmax normalization.
    We adapt its task-specific decoder to a point-wise
    prediction head.

    \item \textbf{GNOT}~\citep{hao2023gnot}
    combines heterogeneous attention with
    coordinate-conditioned mixture-of-experts modules.
    Our implementation uses a single point-feature input
    branch for the simulation datasets.

    \item \textbf{LNO}~\citep{wang2024LNO}
    maps spatial inputs into a fixed set of latent modes,
    performs operator learning in the latent space, and
    reconstructs predictions at the query coordinates.

    \item \textbf{ONO}~\citep{xiao2023ono}
    learns an orthogonal basis for integral operator
    approximation, coupling basis construction with
    the evolution of hidden field representations.

    \item \textbf{CoEvol-NO}~\citep{zeng2026coevol}
    jointly evolves mesh-point features and persistent
    latent states through predictor--corrector updates,
    enabling bidirectional information exchange.

     \item \textbf{AB-UPT}~\citep{alkin2025abupt}
    decouples geometry encoding and physical field prediction
    through a multi-branch architecture, employing anchored
    neural field decoders for high-resolution surface and
    volume predictions.
    
\end{itemize}

F-FNO, Geo-FNO, and LSM are evaluated using adaptations to
three-dimensional point-cloud inputs. Their nonuniform input
projections are normalized relative to the training point count
when evaluating meshes of different sizes. Input and output
interfaces are adjusted to the features and target channels
of each dataset.

We additionally integrate \ours with the following five
backbones to examine its applicability across operator designs:

\begin{itemize}
    \item \textbf{OFormer}~\citep{li2022oformer}
    uses an attention-based encoder to represent input
    functions and a cross-attention decoder to evaluate
    outputs at query locations.
    We use its Galerkin attention variant and query
    predictions at the input mesh points.

    \item \textbf{GeoPT}~\citep{wu2026geopt}
    uses geometry-informed pretraining to initialize neural
    operators for downstream physical prediction.
    We apply \ours during downstream training.

    \item \textbf{Transolver++}~\citep{luo2025transolverplus}
    extends Physics-Attention with an eidetic mechanism
    designed to preserve detailed information during
    point-to-slice aggregation.
    We adapt its input interface to the shared point-wise
    features and operating conditions.

    \item \textbf{Transolver}~\citep{wu2024transolver}
    groups mesh points into learned physical slices,
    applies attention among slice representations, and
    projects the updated information back to mesh points.

    \item \textbf{LinearNO}~\citep{hu2026linearNO}
    uses separately normalized query and key projections
    to aggregate and redistribute information through
    latent states, without additional attention among
    the latent states.
\end{itemize}

Each backbone augmented with \ours is compared with its
original counterpart under the same training setting.
The alignment objective is applied to intermediate
representations during training, leaving the backbone's
inference architecture unchanged.

\subsection{Qualitative visualization settings}

Main text Figure~\ref{fig:qualitative_error} compares point-wise surface prediction errors between each baseline and its \ours-enhanced counterpart. The configurations used for the three columns in each comparison are detailed here. AirCraft and NASA-CRM visualize the absolute pressure-coefficient error $|C_p^{\mathrm{pred}}-C_p^{\mathrm{GT}}|$, whereas DTCHull and DrivAerML visualize the absolute pressure error $|p^{\mathrm{pred}}-p^{\mathrm{GT}}|$. For every baseline--\ours pair in Fig.~\ref{fig:qualitative_error}, the corresponding columns use the same samples, geometries, viewpoints, and ordering. On AirCraft, the three columns share geometry 149 and differ only in flow conditions, with $(M,\alpha,\beta)=(7.0,0^\circ,0^\circ)$, $(7.0,0^\circ,2^\circ)$, and $(7.0,7^\circ,0^\circ)$ from left to right. For NASA-CRM, the three columns correspond to samples 14, 30, and 43 with $(M,\alpha)=(0.696875,-1.820988^\circ)$, $(0.676562,1.882716^\circ)$, and $(0.689063,4.104938^\circ)$, respectively. DTCHull uses cases 119, 126, and 104 with recorded condition angles of $-6.596176^\circ$, $1.408130^\circ$, and $1.651012^\circ$. DrivAerML uses runs 125, 124, and 120, corresponding to three different vehicle geometries. These settings ensure that the paired visualizations in Fig.~\ref{fig:qualitative_error} compare the baseline and \ours under identical test configurations.

\subsection{Hyperparameter Settings and Practical Guidelines}
\label{app:gear_guidelines}

GEAR controls geometric supervision through a relative gradient budget $\rho$, rather than directly tuning the alignment loss weight $\lambda$. As detailed in Appendix~B.3, the effective alignment weight is calibrated using the task and filtered alignment gradient norms. This reduces the need to manually balance loss scales across different physical prediction tasks.

Table~\ref{tab:gear_guidelines} summarizes the main hyperparameter settings and their roles. The controller parameters are kept fixed in our implementation, while the alignment budget $\rho$ provides a direct way to adjust the strength of geometric guidance.

\begin{table}[h]
\centering
\caption{Hyperparameter settings and practical recommendations for \ours.}
\label{tab:gear_guidelines}
\small
\setlength{\tabcolsep}{4pt}
\renewcommand{\arraystretch}{1.1}
\begin{tabularx}{0.9\linewidth}{@{}l l X@{}}
\toprule
Parameter & Setting & Description \\
\midrule
Gradient budget $\rho$
& 0.08 (initial)
& Main parameter for adjusting alignment strength. \\

Temperature $\tau$
& 0.2
& Controls feature-relation distributions. \\

Adaptation rate $\eta_s$
& 0.04
& Controls guidance-state updates. \\

EMA coefficient $\beta$
& 0.8
& Smooths cross-batch utility estimates. \\

Utility temperature $T_u$
& 0.01
& Controls sensitivity to utility changes. \\

Warm-up
& 10 epochs
& Initial controller warm-up period. \\

Voxel resolutions
& $\{4,8\}$
& Default multi-scale geometric neighborhoods. \\

Candidates
& 8 per point
& Local candidates for relational alignment. \\

Alignment position
& Early/intermediate
& Prefer early intermediate representations. \\

Guidance duration
& Adaptive
& Determined by the controller. \\
\bottomrule
\end{tabularx}
\end{table}

For a new dataset, we recommend starting with the settings in Table~\ref{tab:gear_guidelines} and applying alignment to an early intermediate representation. If further tuning is needed, we suggest searching $\rho\in\{0.04,0.08,0.16\}$ using validation cases, while keeping the remaining parameters fixed. 

The adaptive controller adjusts the duration of geometric guidance based on cross-batch utility, removing the need to manually specify a fixed stopping epoch. Our sensitivity analysis in Appendix~\ref{app:rho_sensitivity} further shows that GEAR improves prediction accuracy across the tested alignment budgets on DrivAerML and NASA-CRM. These results provide a practical starting point for applying GEAR to new simulation tasks, although sensitivity to other controller parameters has not been systematically evaluated.

\section{Additional Analysis}
\label{appendix:analysis}

This section provides supplementary derivations for the surrogate
implementation, relational alignment, gradient filtering, and
adaptive geometric guidance of \ours. We follow the notation
introduced in the main text.

\subsection{Preliminary: Surrogate Objective}
\label{appendix:surrogate}

A surrogate objective provides a convenient way to propagate a
prescribed gradient through an intermediate representation.
For $\mathbf H=[\mathbf h_1,\ldots,\mathbf h_N]^\top$ and desired
auxiliary gradients $\mathbf v_i$, define
\begin{equation}
\mathcal L_{\mathrm{sur}}
=
\sum_i
\mathbf h_i^\top\operatorname{sg}(\mathbf v_i),
\end{equation}
where $\operatorname{sg}(\cdot)$ denotes stop-gradient.
During backpropagation, $\mathbf v_i$ is treated as constant,
giving
\begin{equation}
\nabla_{\mathbf h_i}\mathcal L_{\mathrm{sur}}
=
\mathbf v_i,
\qquad
\nabla_\theta\mathcal L_{\mathrm{sur}}
=
\sum_i
\left(
\frac{\partial\mathbf h_i}{\partial\theta}
\right)^\top
\mathbf v_i.
\label{eq:appendix-surrogate-gradient}
\end{equation}
This construction also applies when $\mathbf v_i$ is computed
from the current representations or their gradients, since
stop-gradient prevents differentiation through its construction.

In \ours, we set
$\mathbf v_i=\lambda\tilde{\mathbf a}_i$, where
$\tilde{\mathbf a}_i$ is the filtered alignment gradient.
Backpropagating the task loss together with the surrogate yields
\begin{equation}
\nabla_{\mathbf h_i}
\left(
\mathcal L_{\mathrm{task}}+\mathcal L_{\mathrm{sur}}
\right)
=
\mathbf t_i+\lambda\tilde{\mathbf a}_i
=
\mathbf g_i.
\end{equation}
The surrogate therefore implements the representation-level
gradient rule in the main text. Its parameter gradient on batch
$B_a$ defines the geometric direction
$\mathbf d_a=\nabla_\theta\mathcal L_{\mathrm{sur}}(B_a)$
used to evaluate cross-batch utility.

\subsection{Relational Alignment}
\label{appendix:relational-alignment}

For a fixed training batch, let
$q_{ij}=\operatorname{sim}(\mathbf h_i,\mathbf h_j)/\tau$.
The empirical alignment objective is
\begin{equation}
\mathcal L_{\mathrm{align}}
=
\frac{1}{|\mathcal V|}
\sum_{i\in\mathcal V}
\sum_{j\in\mathcal C_i}
p_{ij}^{G}\log\frac{p_{ij}^{G}}{p_{ij}^{H}},
\qquad
p_{ij}^{H}
=
\frac{\exp(q_{ij})}
{\sum_{k\in\mathcal C_i}\exp(q_{ik})}.
\end{equation}
Since the geometric target is independent of the hidden
representations, using
$\partial\log p_{ik}^{H}/\partial q_{ij}
=\mathbb I[k=j]-p_{ij}^{H}$ gives
\begin{align}
\frac{\partial\mathcal L_{\mathrm{align}}}{\partial q_{ij}}
&=
-\frac{1}{|\mathcal V|}
\sum_{k\in\mathcal C_i}
p_{ik}^{G}
\left(\mathbb I[k=j]-p_{ij}^{H}\right)
=
\frac{1}{|\mathcal V|}
\left(p_{ij}^{H}-p_{ij}^{G}\right).
\label{eq:appendix-alignment-gradient}
\end{align}
Thus, alignment increases relation logits that are underestimated
relative to the geometric target and decreases those that are
overestimated.

For nonzero features, cosine similarity also satisfies
\begin{equation}
\operatorname{sim}(r_i\mathbf Q\mathbf h_i,
                  r_j\mathbf Q\mathbf h_j)
=
\operatorname{sim}(\mathbf h_i,\mathbf h_j),
\end{equation}
where $\mathbf Q$ is orthogonal and $r_i,r_j>0$.
These transformations preserve the induced relation distributions
and the alignment loss. Geometric supervision therefore
constrains local relations while leaving freedom in the feature
coordinate system and feature norms.

\subsection{Properties of Gradient Filtering}
\label{appendix:gradient-filtering}

The point-wise filtering rule can be formulated as
\begin{equation}
\tilde{\mathbf a}_i
=
\underset{\mathbf v\in\mathbb R^d}{\operatorname{argmin}}
\;\frac{1}{2}\|\mathbf v-\mathbf a_i\|_2^2
\quad
\text{subject to}
\quad
\langle\mathbf t_i,\mathbf v\rangle\geq 0.
\label{eq:appendix-projection-problem}
\end{equation}
It selects the closest alignment direction compatible with the
task gradient.

For $\mathbf t_i\neq\mathbf 0$, the Lagrangian is
\begin{equation}
\mathcal J(\mathbf v,\mu)
=
\frac{1}{2}\|\mathbf v-\mathbf a_i\|_2^2
-\mu\langle\mathbf t_i,\mathbf v\rangle,
\qquad \mu\geq 0.
\end{equation}
Stationarity gives $\mathbf v=\mathbf a_i+\mu\mathbf t_i$.
Together with feasibility and complementary slackness, this yields
\begin{equation}
\mu^\star
=
\frac{\max(-\langle\mathbf t_i,\mathbf a_i\rangle,0)}
{\|\mathbf t_i\|_2^2},
\end{equation}
and hence
\begin{equation}
\tilde{\mathbf a}_i
=
\mathbf a_i
-
\frac{\min(\langle\mathbf t_i,\mathbf a_i\rangle,0)}
{\|\mathbf t_i\|_2^2}\mathbf t_i.
\label{eq:appendix-projection}
\end{equation}
When $\mathbf t_i=\mathbf 0$, the constraint is automatically
satisfied and we retain $\tilde{\mathbf a}_i=\mathbf a_i$.

Two properties follow:
\begin{align}
\langle\mathbf t_i,\tilde{\mathbf a}_i\rangle
&=
\max(\langle\mathbf t_i,\mathbf a_i\rangle,0)
\geq 0,
\label{eq:appendix-compatibility}\\
\|\tilde{\mathbf a}_i\|_2^2
&=
\|\mathbf a_i\|_2^2
-
\frac{
\min(\langle\mathbf t_i,\mathbf a_i\rangle,0)^2
}{
\|\mathbf t_i\|_2^2
}
\leq\|\mathbf a_i\|_2^2,
\label{eq:appendix-projection-norm}
\end{align}
where the subtracted term is defined as zero when
$\mathbf t_i=\mathbf 0$.
Thus, filtering removes the conflicting component without
increasing the alignment-gradient norm.
These properties hold at the representation where filtering
is applied; cross-batch utility evaluates the resulting
direction after it is mapped into parameter space.

Let $\mathbf T$ and $\tilde{\mathbf A}$ stack the task and filtered
alignment gradients over points. The effective weight $\lambda$
is calibrated using a relative budget $\rho\geq 0$:
\begin{equation}
\lambda
=
\begin{cases}
\displaystyle
\rho s_e
\frac{\|\mathbf T\|_F}{\|\tilde{\mathbf A}\|_F},
& \|\tilde{\mathbf A}\|_F>0,\\[6pt]
0,
& \|\tilde{\mathbf A}\|_F=0.
\end{cases}
\label{eq:appendix-gradient-calibration}
\end{equation}
Consequently,
\begin{equation}
\|\lambda\tilde{\mathbf A}\|_F
\leq
\rho s_e\|\mathbf T\|_F,
\label{eq:appendix-gradient-budget}
\end{equation}
with equality when $\tilde{\mathbf A}\neq\mathbf 0$ under the
analytical normalization.
In implementation, numerical denominator floors and an upper
cap on $\lambda$ can only reduce this budget.
The calibration expresses alignment strength relative to the
current task gradient.

\subsection{Adaptive Geometric Guidance}
\label{appendix:adaptive-guidance}

The cross-batch utility controls the internal guidance state
through
\begin{align}
\bar u_e
&=
\beta\bar u_{e-1}+(1-\beta)u_e,\\
z_{e+1}
&=
\operatorname{clip}_{[0,1]}
\left(
z_e+\eta_s\tanh\left(\frac{\bar u_e}{T_u}\right)
\right).
\end{align}
Starting from $z_0=s_0=1$, the effective guidance strength is
\begin{equation}
s_{e+1}=\min(s_e,z_{e+1}).
\label{eq:appendix-guidance-update}
\end{equation}
Equivalently, $s_e=\min_{0\leq k\leq e}z_k$.
Since $z_e\in[0,1]$, it follows that
\begin{equation}
0\leq s_{e+1}\leq s_e\leq 1.
\end{equation}
Negative smoothed utility decreases the internal state, while
zero utility leaves it unchanged.
Positive utility may increase $z_e$, but cannot restore
previously released guidance because of
Equation~\eqref{eq:appendix-guidance-update}.
Once $s_e=0$, geometric guidance remains inactive.

Together with Equation~\eqref{eq:appendix-gradient-budget},
this progressively restricts the relative contribution of
geometric alignment as guidance is released.

\begin{figure*}[t]
    \centering
    \includegraphics[width=\textwidth]{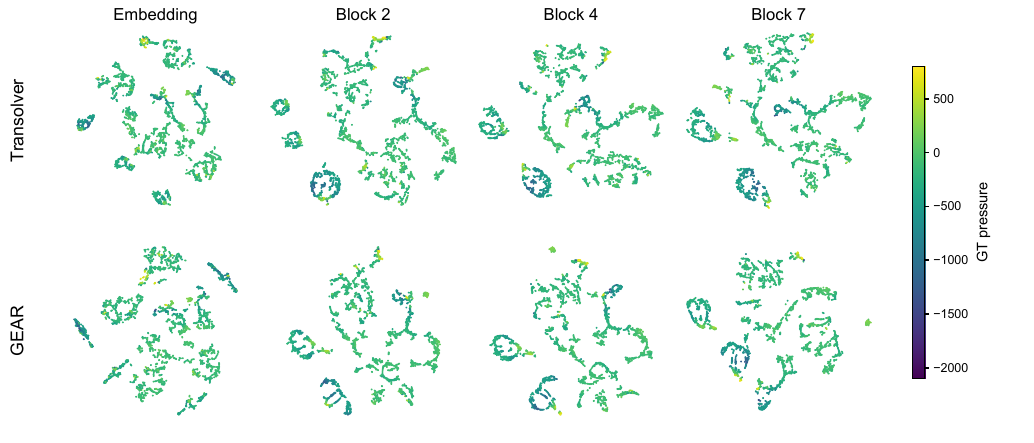}
   \caption{Pressure-colored t-SNE visualizations of frozen representations on DrivAerML. Rows show Transolver and \ours, while columns correspond to the embedding and blocks 2, 4, and 7. Colors denote ground-truth pressure; each projection is fitted independently.}
\label{fig:representation_tsne}
\end{figure*}

\begin{figure*}[t]
    \centering
    \includegraphics[width=\textwidth]
        {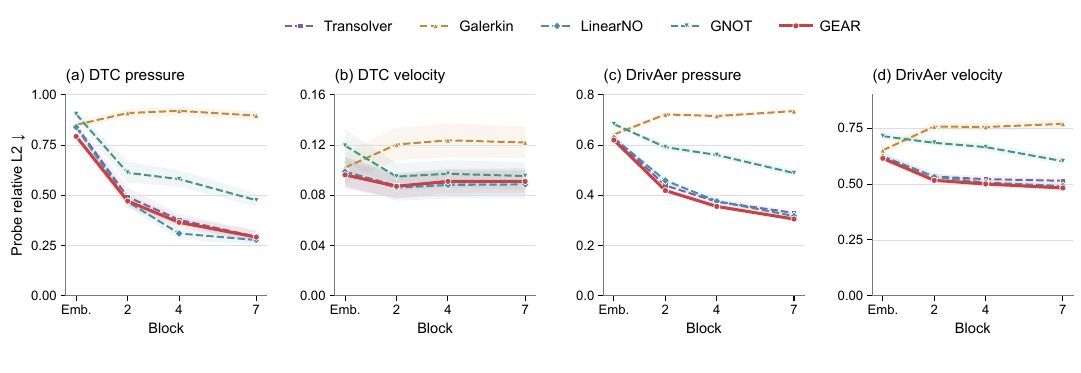}
    \caption{Frozen-feature linear probing across network depth on DTCHull and DrivAerML. Lower relative $\ell_2$ indicates better linear decodability of the physical quantities; shaded regions denote 95\% bootstrap confidence intervals.}
\label{fig:representation_probes}
\end{figure*}

\section{Analysis of Learned Representations}
\label{sec:representation_analysis}

We further analyze how geometric alignment affects the internal representations learned by the operator. Figure~\ref{fig:representation_tsne} visualizes frozen representations from different depths using the same DrivAerML geometry. Since each t-SNE projection is fitted independently, we focus on the local organization with respect to pressure rather than absolute cluster positions. Compared with vanilla Transolver, \ours exhibits clearer pressure-consistent organization across deeper representations, suggesting that geometric alignment influences how physically relevant variations are structured in the hidden space.

To quantify this behavior beyond visualization, we fit identical linear probes to frozen representations from several neural operators (Fig.~\ref{fig:representation_probes}). The probing error generally decreases with depth for \ours, and its deeper representations remain among the most linearly decodable across the evaluated pressure and velocity targets. The advantage is not uniform at every layer or task, but the overall trend suggests that geometric alignment helps retain task-relevant physical information in a form that is easier to recover with a simple readout. Together, these analyses indicate that \ours changes not only the final prediction accuracy but also the organization of intermediate physical representations.

\section{Additional results}

\subsection{Component Ablation}
Table~\ref{tab:component_ablation} examines the contributions of gradient filtering and adaptive geometric guidance under a fixed gradient budget of $\rho=0.02$. Persistent alignment does not consistently improve prediction accuracy, and gradient filtering alone is insufficient to address this issue. While fixed linear and cosine decay schedules alleviate the degradation, adaptive guidance achieves comparable performance to cosine decay on DrivAerML and better results on Car--Crash. Moreover, removing gradient filtering from the adaptive variant substantially degrades performance, suggesting that gradient filtering and adaptive guidance play complementary roles in regulating geometric supervision.

\begin{table*}[h]
\centering
\caption{Component Ablation of \ours.}
\label{tab:component_ablation}
\small
\begin{tabular}{lccccc}
\toprule
& & & & \multicolumn{2}{c}{Relative $L_2$ error $\downarrow$} \\
\cmidrule(lr){5-6}
Method & Alignment & Filtering & Schedule
       & DrivAerML & Car-Crash \\
\midrule
Vanilla
& -- & -- & -- & 0.2768 & 0.1887 \\

Alignment only
& $\checkmark$ & -- & Constant
& 0.3002 & 0.1908 \\

Filtered alignment
& $\checkmark$ & $\checkmark$ & Constant
& 0.4032 & 0.1886 \\

Filtered alignment + linear decay
& $\checkmark$ & $\checkmark$ & Linear
& 0.2771 & 0.1842 \\

Filtered alignment + cosine decay
& $\checkmark$ & $\checkmark$ & Cosine
& 0.2720 & 0.1850 \\

\ours w/o filtering
& $\checkmark$ & -- & Adaptive
& 0.3221 & 0.1828 \\

\midrule
\ours (ours)
& $\checkmark$ & $\checkmark$ & Adaptive
& \textbf{0.2718} & \textbf{0.1715} \\
\bottomrule
\end{tabular}
\end{table*}

\subsection{Training Efficiency and Cost}
\label{sec:appendix_convergence_cost}

We further examine the computational cost associated with the reduction in optimization steps. Additional convergence curves are reported across different backbone depths, while normalized time-to-target is estimated from complete-run runtimes and the number of steps required to reach matched training-loss targets.

\begin{figure*}[h]
\centering
\begin{subfigure}[t]{0.32\textwidth}
\centering
\includegraphics[width=\linewidth]{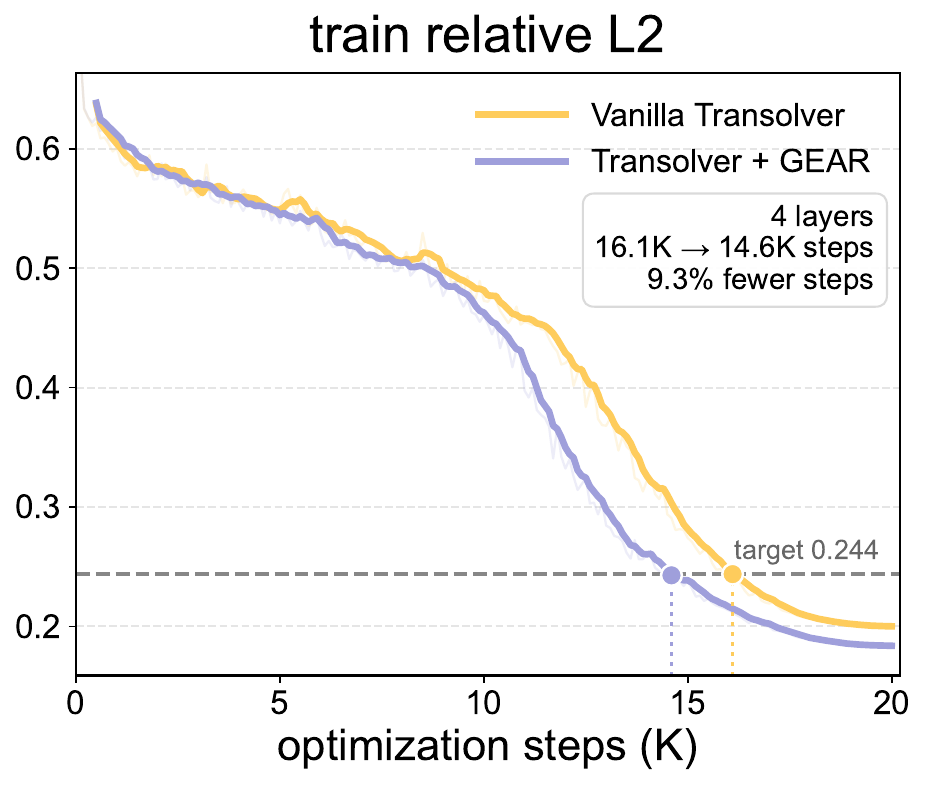}
\caption{Transolver, 4 layers.}
\end{subfigure}
\hfill
\begin{subfigure}[t]{0.32\textwidth}
\centering
\includegraphics[width=\linewidth]{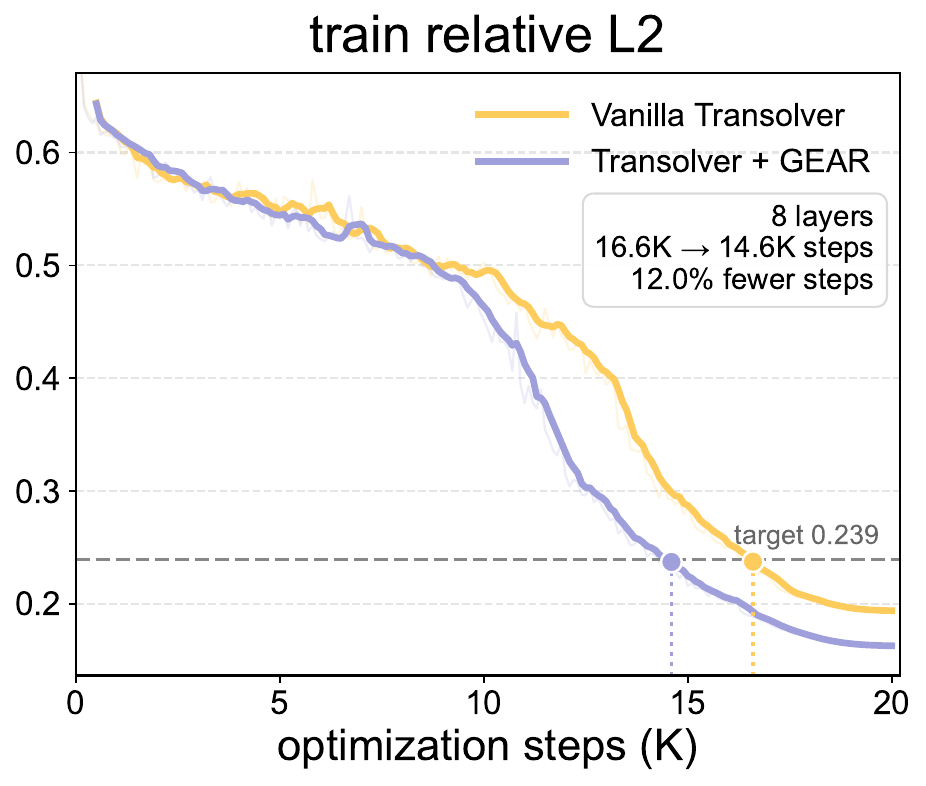}
\caption{Transolver, 8 layers.}
\end{subfigure}
\hfill
\begin{subfigure}[t]{0.32\textwidth}
\centering
\includegraphics[width=\linewidth]{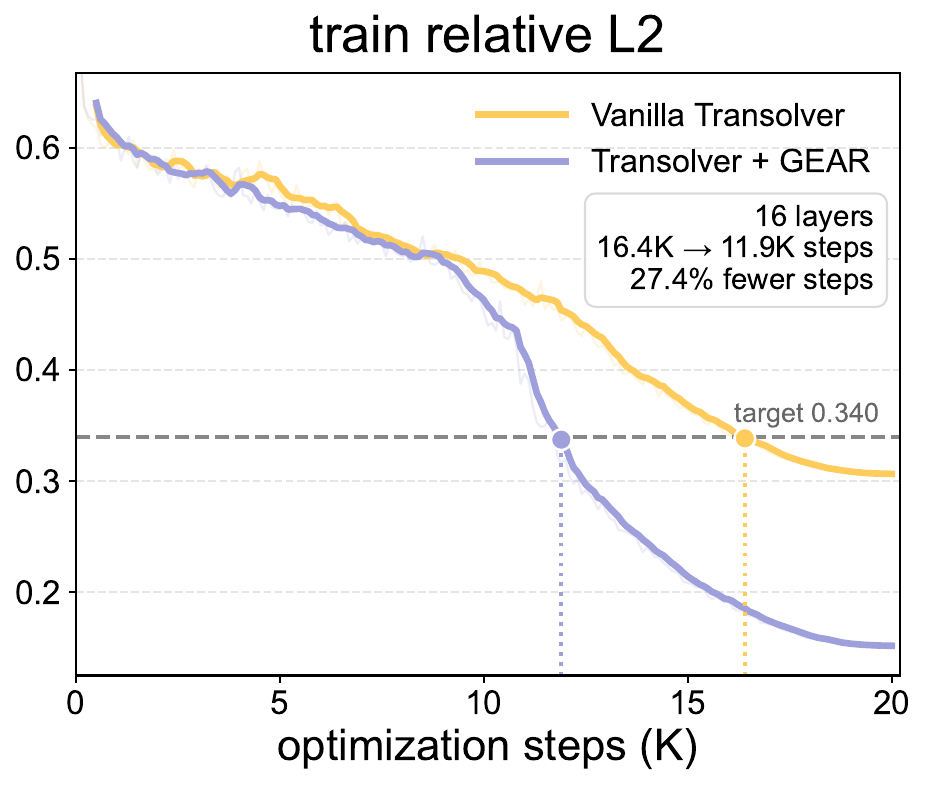}
\caption{Transolver, 16 layers.}
\end{subfigure}

\par\smallskip

\begin{subfigure}[t]{0.32\textwidth}
\centering
\includegraphics[width=\linewidth]{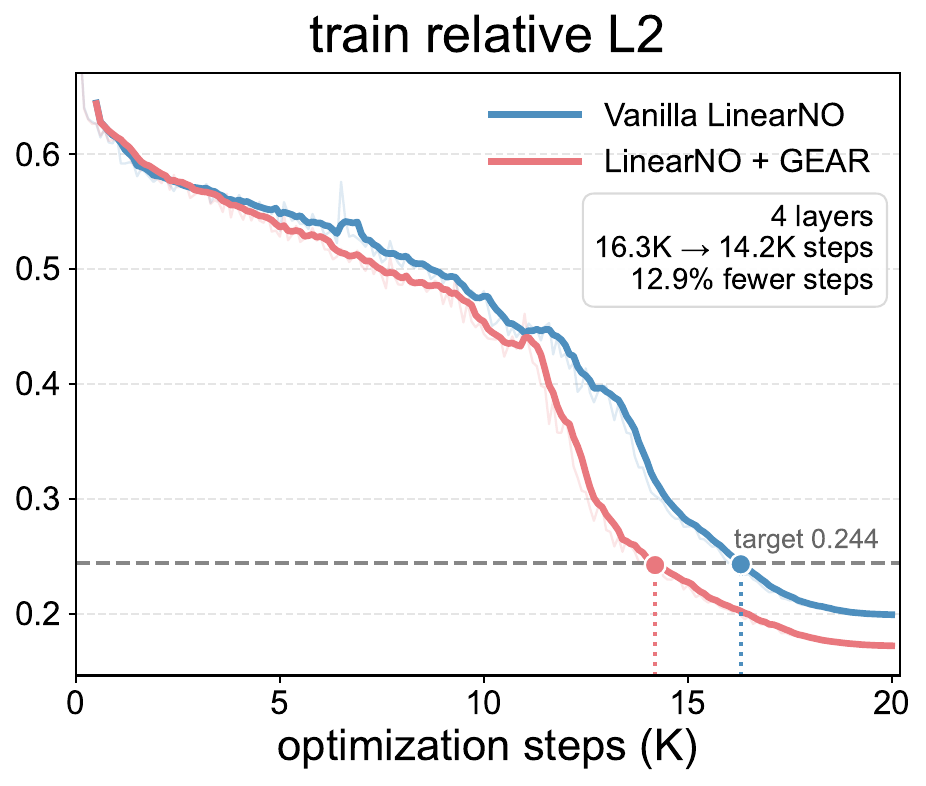}
\caption{LinearNO, 4 layers.}
\end{subfigure}
\hfill
\begin{subfigure}[t]{0.32\textwidth}
\centering
\includegraphics[width=\linewidth]{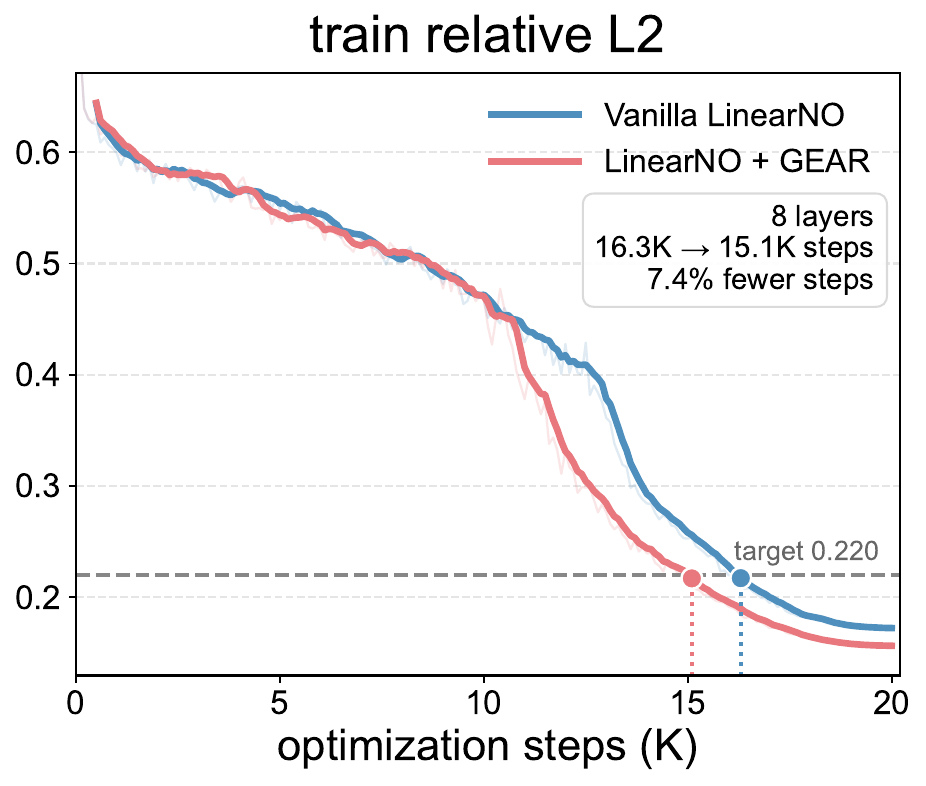}
\caption{LinearNO, 8 layers.}
\end{subfigure}
\hfill
\begin{subfigure}[t]{0.32\textwidth}
\centering
\includegraphics[width=\linewidth]{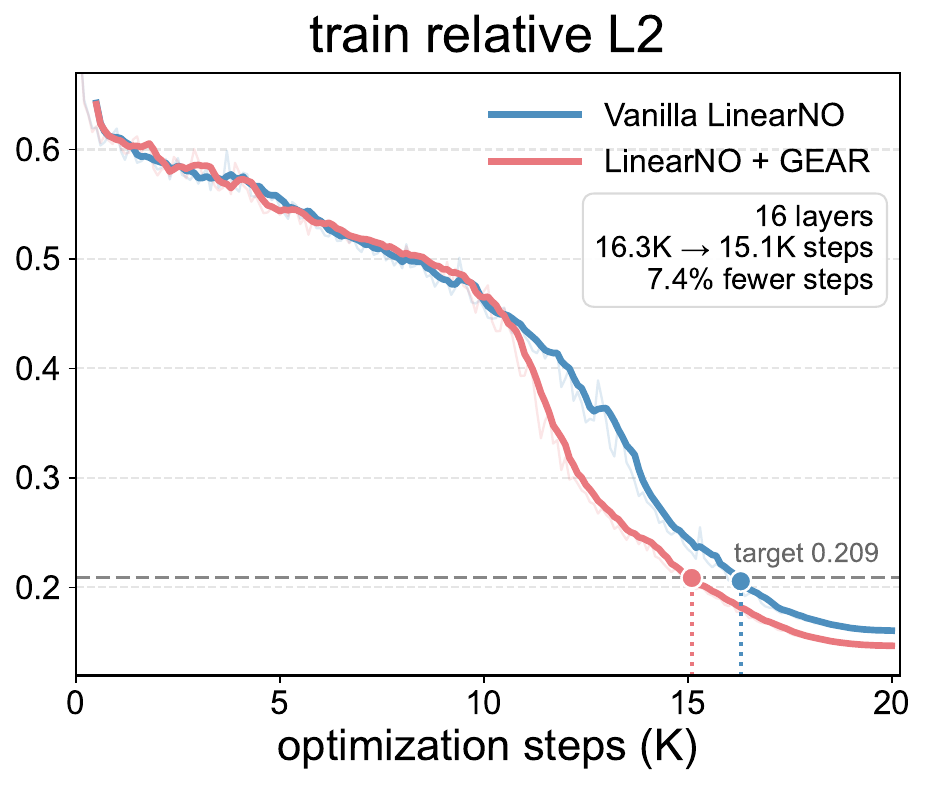}
\caption{LinearNO, 16 layers.}
\end{subfigure}

\caption{Additional convergence curves on DrivAerML across different network depths. Transolver (top) and LinearNO (bottom) are evaluated at 4, 8, and 16 layers; the 12-layer results are reported in the main text. Solid curves show five-epoch moving averages of training relative $L_2$, horizontal dashed lines denote matched-loss targets, and vertical dotted lines mark the corresponding steps to target.}
\label{fig:appendix_convergence}
\end{figure*}

Across all tested depths, \ours reaches the matched training-loss target in fewer optimization steps, with reductions ranging from $7.4\%$ to $27.4\%$. However, fewer optimization steps do not necessarily imply lower wall-clock cost.

Table~\ref{tab:gear_time_to_target} reports the measured complete-run times and estimated time-to-target ratios. Let $S_m$ denote the steps required to reach the matched loss, $N_m$ the total training steps, and $T_m$ the complete-run time. We estimate
\begin{equation}
\widehat{t}_m=S_m\frac{T_m}{N_m},
\qquad
\widehat{R}=
\frac{\widehat{t}_{\mathrm{G}}}{\widehat{t}_{\mathrm{V}}},
\end{equation}
where $\mathrm{G}$ and $\mathrm{V}$ denote \ours and Vanilla. This estimate uses the average complete-run time per step and does not represent directly measured time-to-target.

\begin{table}[t]
\centering
\caption{Training efficiency on DrivAerML. V/G denotes Vanilla/GEAR. Complete-run times include initialization, data loading, training, and evaluation over 200 epochs. Estimated time-to-target ratios are normalized to Vanilla ($1.00\times$).}
\label{tab:gear_time_to_target}
\footnotesize
\setlength{\tabcolsep}{3pt}
\renewcommand{\arraystretch}{1.1}
\begin{tabular*}{\linewidth}{@{\extracolsep{\fill}}lcccccc@{}}
\toprule
Backbone & Layers & Target
& Steps (V/G) & Reduction
& Time (h, V/G) & Est. ratio \\
\midrule
Transolver & 4 & 0.2440
& 16.1K / 14.6K & 9.3\%
& 1.16 / 1.64 & $1.28\times$ \\
Transolver & 12 & 0.3526
& 16.7K / 12.2K & 26.9\%
& 3.38 / 4.57 & $0.99\times$ \\
Transolver & 16 & 0.3398
& 16.4K / 11.9K & 27.4\%
& 4.50 / 6.05 & $0.98\times$ \\
\midrule
LinearNO & 4 & 0.2441
& 16.3K / 14.2K & 12.9\%
& 1.32 / 2.01 & $1.33\times$ \\
LinearNO & 12 & 0.2138
& 16.5K / 14.2K & 13.9\%
& 3.86 / 5.77 & $1.29\times$ \\
LinearNO & 16 & 0.2090
& 16.3K / 15.1K & 7.4\%
& 5.14 / 7.66 & $1.38\times$ \\
\bottomrule
\end{tabular*}
\end{table}

The reduced optimization steps only partially offset the additional computation of \ours. The 12- and 16-layer Transolver configurations approach estimated time parity, while the remaining settings incur higher costs.

To further characterize the computational cost, we profile a 12-layer Transolver on DrivAerML using one A100 GPU, with 500 measured steps and a separate timing control. The additional computation mainly comes from extracting task gradients at the aligned hidden representations ($236.18$ ms/step), while geometric relation construction remains lightweight: candidate construction and relation forward require only $1.90$ and $3.29$ ms/step, respectively. Gradient projection and surrogate construction take another $1.51$ ms/step, and the controller utility probe contributes approximately $10.48$ ms/step when amortized over 100 steps.

The measured epoch times are $56.16$ s for Vanilla and
$82.01$ s for \ours during active geometric guidance.
The additional cost primarily arises from gradient
extraction at intermediate representations, while
geometric relation construction accounts for only a
small fraction of the overall computation.

\textbf{Matched wall-clock comparison.}
To further examine the practical trade-off between
training cost and prediction accuracy, we compare
\ours and Vanilla under matched wall-clock budgets.
Table~\ref{tab:gear_wall_clock} reports both prediction
errors at different training durations and the observed
time required to reach different prediction-error targets.

\begin{table}[ht]
\centering
\caption{Prediction error at matched training times and the
first observed time to reach each error target.
Percentages are relative to Vanilla.}
\label{tab:gear_wall_clock}
\footnotesize
\setlength{\tabcolsep}{2pt}
\renewcommand{\arraystretch}{1.05}

\begin{minipage}[t]{0.485\linewidth}
\centering
\begin{tabular*}{\linewidth}{@{\extracolsep{\fill}}cccc@{}}
\toprule
\multicolumn{4}{c}{
    \textit{(a) Relative $L_2$ error at matched times}
} \\
\midrule
Time (h) & Vanilla & +\ours & Reduction \\
\midrule
2.51 & 0.4364 & \textbf{0.3564} & 18.32\% \\
3.14 & 0.4212 & \textbf{0.2866} & 31.96\% \\
3.77 & 0.3496 & \textbf{0.2560} & 26.78\% \\
4.19 & 0.2716 & \textbf{0.2199} & 19.05\% \\
4.71 & 0.2545 & \textbf{0.2060} & 19.05\% \\
5.23 & 0.2228 & \textbf{0.1931} & 13.33\% \\
5.65 & 0.2145 & \textbf{0.1900} & 11.41\% \\
5.97 & 0.2128 & \textbf{0.1899} & 10.78\% \\
6.28 & 0.2134 & \textbf{0.1898} & 11.05\% \\
\bottomrule
\end{tabular*}
\end{minipage}\hfill
\begin{minipage}[t]{0.485\linewidth}
\centering
\begin{tabular*}{\linewidth}{@{\extracolsep{\fill}}cccc@{}}
\toprule
\multicolumn{4}{c}{
    \textit{(b) Time (h) to reach each error target}
} \\
\midrule
Target & Vanilla & +\ours & Time saved \\
\midrule
0.40 & 3.77 & \textbf{2.51} & 33.4\% \\
\addlinespace[1.05\normalbaselineskip]
0.35 & 3.77 & \textbf{3.14} & 16.7\% \\
\addlinespace[1.05\normalbaselineskip]
0.30 & 4.19 & \textbf{3.14} & 25.1\% \\
\addlinespace[1.05\normalbaselineskip]
0.25 & 5.23 & \textbf{4.19} & 19.9\% \\
\addlinespace[1.05\normalbaselineskip]
0.20 & Not reached & \textbf{5.23} & -- \\
\bottomrule
\end{tabular*}
\end{minipage}
\end{table}

As shown in Table~\ref{tab:gear_wall_clock}(a),
\ours consistently achieves lower prediction errors
across all evaluated time budgets. The improvement
is particularly pronounced during the earlier stages
of training and generally narrows as training progresses.
This observation is consistent with our motivation
for adaptive geometric guidance, where geometry provides
structural supervision early in training and gradually
relinquishes its influence as task-specific representations
emerge. Even after 6.28 hours of training, \ours reduces
the relative $L_2$ error from $0.2134$ to $0.1898$,
corresponding to an improvement of $11.05\%$.
Table~\ref{tab:gear_wall_clock}(b) further shows that
\ours reaches the four targets attained by both methods
with approximately $17\%$--$33\%$ less wall-clock time.
For the more stringent error target of $0.20$, \ours
reaches the target within 5.23 hours, while Vanilla
remains above it throughout the evaluated budget.
These results suggest that faster improvements in
prediction accuracy can compensate for the additional
training computation introduced by geometric guidance.
Meanwhile, \ours preserves the original inference
architecture without introducing additional computation
at deployment.

\begin{table}[ht]
    \centering
    \caption{
        Representative improvements on additional backbones.
        Results are overall relative $L_2$ errors on complete test
        meshes. Galerkin uses a replacement baseline trained under
        the same settings.
    }
    \label{tab:additional_backbone_gains}
    \small
    \setlength{\tabcolsep}{7pt}
    \begin{tabular}{llccc}
        \toprule
        Dataset & Backbone & Baseline & +GEAR & Reduction \\
        \midrule
        NASA--CRM
        & LaMO      & 0.0961 & \textbf{0.0863} & 10.19\% \\
        & CoEvol-NO & 0.5394 & \textbf{0.0883} & 83.64\% \\
        \midrule
        Car--Crash
        & CoEvol-NO & 0.2035 & \textbf{0.2000} & 1.68\% \\
        & GNOT      & 0.1867 & \textbf{0.1838} & 1.54\% \\
        \midrule
        DTCHull
        & LaMO      & 0.1986 & \textbf{0.1441} & 27.44\% \\
        & Galerkin  & 0.6463 & \textbf{0.5152} & 20.29\% \\
        \midrule
        DrivAerML
        & LaMO      & 0.2435 & \textbf{0.2237} & 8.15\% \\
        & AB-UPT    & 0.2825 & \textbf{0.2487} & 11.95\% \\
        \bottomrule
    \end{tabular}
\end{table}

\begin{table}[ht]
    \centering
    \caption{
        Channel-wise relative $L_2$ errors on DTCHull.
        Errors are computed separately for each output channel
        on complete test meshes and averaged over the 20 test cases.
        Galerkin uses the same replacement baseline as
        Table~\ref{tab:additional_backbone_gains}.
    }
    \label{tab:dtchull_channel_gains}
    \small
    \setlength{\tabcolsep}{5pt}
    \begin{tabular}{lcccccc}
        \toprule
        & \multicolumn{3}{c}{LaMO}
        & \multicolumn{3}{c}{Galerkin} \\
        \cmidrule(lr){2-4}
        \cmidrule(lr){5-7}
        Quantity
        & Baseline & +GEAR & Reduction
        & Baseline & +GEAR & Reduction \\
        \midrule
        Pressure $p$
        & 0.1985 & \textbf{0.1441} & 27.44\%
        & 0.6466 & \textbf{0.5154} & 20.29\% \\
        Velocity $u_x$
        & 0.1927 & \textbf{0.1294} & 32.86\%
        & 0.2076 & \textbf{0.1860} & 10.40\% \\
        Velocity $u_y$
        & 1.0036 & \textbf{0.9574} & 4.60\%
        & 0.9997 & \textbf{0.9539} & 4.58\% \\
        Velocity $u_z$
        & 0.9654 & \textbf{0.8936} & 7.44\%
        & 0.9835 & \textbf{0.8975} & 8.75\% \\
        \bottomrule
    \end{tabular}
\end{table}

\begin{table}[h]
    \centering
    \caption{
        Channel-wise relative $L_2$ errors of LaMO with and without
        GEAR on DrivAerML.
        Errors are computed separately for each output channel
        on complete test meshes and averaged over the 20 test cases.
    }
    \label{tab:drivaerml_channel_gains}
    \small
    \setlength{\tabcolsep}{12pt}
    \begin{tabular}{lccc}
        \toprule
        Quantity & Baseline & +GEAR & Reduction \\
        \midrule
        Pressure $p$
        & 0.2414 & \textbf{0.2216} & 8.19\% \\
        Velocity $u_x$
        & 0.4245 & \textbf{0.4057} & 4.42\% \\
        Velocity $u_y$
        & 0.8389 & \textbf{0.7349} & 12.40\% \\
        Velocity $u_z$
        & 0.7732 & \textbf{0.7510} & 2.87\% \\
        \bottomrule
    \end{tabular}
\end{table}

\begin{table}[h]
    \centering
    \caption{
        Regional improvements for selected backbone--dataset
        combinations. Relative $L_2$ errors are computed jointly
        over the output channels within each region and averaged
        over test cases. Galerkin uses the same replacement
        baseline as Tables~\ref{tab:additional_backbone_gains}
        and~\ref{tab:dtchull_channel_gains}.
    }
    \label{tab:regional_backbone_gains}
    \small
    \setlength{\tabcolsep}{6pt}
    \begin{tabular}{lllccc}
        \toprule
        Dataset & Backbone & Region
        & Baseline & +GEAR & Reduction \\
        \midrule
        DTCHull & LaMO & Volume
        & 0.1749 & \textbf{0.1192} & 31.89\% \\
        & & Surface
        & 0.3094 & \textbf{0.2476} & 19.98\% \\
        \addlinespace
        & Galerkin & Volume
        & 0.5924 & \textbf{0.4773} & 19.42\% \\
        & & Surface
        & 0.9078 & \textbf{0.6972} & 23.20\% \\
        \midrule
        DrivAerML & LaMO & Volume
        & 0.2328 & \textbf{0.2119} & 9.00\% \\
        & & Surface
        & 0.2869 & \textbf{0.2712} & 5.46\% \\
        \bottomrule
    \end{tabular}
\end{table}

\subsection{Additional Quantitative Analysis}
\label{app:additional_quantitative}

We provide additional quantitative results to examine \ours beyond the backbone--dataset combinations reported in the main paper. The analysis covers additional neural operator backbones, individual prediction channels, and spatial regions on DTCHull and DrivAerML.

\textbf{Additional backbones.} Table~\ref{tab:additional_backbone_gains} shows that the improvements from \ours extend to several additional operator architectures. The gains vary substantially across backbone--dataset pairs, ranging from modest improvements on Car--Crash to larger reductions on NASA--CRM and DTCHull. For example, LaMO improves by $10.19\%$ on NASA--CRM and $27.44\%$ on DTCHull, while Galerkin improves by $20.29\%$ on DTCHull. We further evaluate \ours on AB-UPT~\citep{alkin2025abupt}, which employs a multi-branch architecture with explicit geometry encoding and anchored neural field decoders. Despite its dedicated geometric modeling mechanisms, \ours further reduces its overall relative $L_2$ error by $11.95\%$ on DrivAerML. These results suggest that relational alignment can complement different architectural designs, including those that already explicitly incorporate geometric information.

\textbf{Channel-wise behavior.} Tables~\ref{tab:dtchull_channel_gains} and~\ref{tab:drivaerml_channel_gains} further decompose the overall error into individual physical quantities. On DTCHull, both LaMO and Galerkin improve across all four output channels, with the largest reductions appearing in pressure and $u_x$, while the gains on $u_y$ and $u_z$ are more moderate. A similar pattern of non-uniform improvement appears on DrivAerML, where LaMO benefits across all channels but with different magnitudes. These results indicate that the effect of geometric alignment is not restricted to a single predicted variable, although some physical quantities benefit more strongly than others.

\textbf{Regional behavior.} Table~\ref{tab:regional_backbone_gains} separates the prediction errors over volume and surface regions. Improvements are observed in both regions for DTCHull and DrivAerML, but their relative magnitude depends on the backbone and dataset. For instance, LaMO gains more strongly in the DTCHull volume, whereas Galerkin shows a slightly larger reduction on the surface. This suggests that the benefit of \ours is not confined to a particular spatial region, but depends on how the underlying operator represents geometry and physical fields.

\subsection{Sensitivity to Alignment Budget}
\label{app:rho_sensitivity}

We examine the sensitivity of GEAR to the relative gradient budget $\rho$ on DrivAerML and NASA-CRM using Transolver. All experiments are trained for 200 epochs with a single seed.

\begin{table}[h]
\centering
\caption{Sensitivity to the alignment budget $\rho$.
Full-mesh relative $L_2$ errors ($\downarrow$).
DrivAerML uses voxel resolutions $\{4,8\}$,
while NASA-CRM uses $r=8$ with alignment at
the second layer. -- denotes an untested setting.}
\label{tab:rho_sensitivity}
\small
\setlength{\tabcolsep}{6pt}
\begin{tabular}{ccc}
\toprule
$\rho$ & DrivAerML & NASA-CRM \\
\midrule
Vanilla & 0.2768 & 0.1015 \\
0.04 & 0.2410 & 0.0862 \\
0.06 & 0.2479 & 0.0858 \\
0.08 & 0.2370 & 0.0852 \\
0.10 & 0.2359 & 0.0898 \\
0.12 & 0.2401 & 0.0859 \\
0.16 & 0.2345 & 0.0849 \\
\bottomrule
\end{tabular}
\end{table}

As shown in Table~\ref{tab:rho_sensitivity}, \ours consistently improves prediction accuracy across all evaluated alignment budgets. On DrivAerML, the relative error reductions range from 10.4\% to 15.3\%, while NASA-CRM achieves improvements of 11.5\%--16.4\%. Although the performance varies with $\rho$, the improvements remain consistent across the tested range, suggesting that \ours does not rely on a narrowly tuned alignment budget.

\subsection{Multi-Seed Evaluation}
\label{app:multi_seed}

We further examine the reliability of \ours across different random seeds. Experiments are repeated on five engineering datasets using Transolver and LinearNO, with three training seeds under fixed data splits and identical training settings.

\begin{table}[t]
\centering
\caption{Multi-seed evaluation across five engineering datasets. Full-mesh relative $L_2$ errors ($\downarrow$) are reported as mean $\pm$ sample standard deviation over three training seeds. All models use eight layers and are trained for 200 epochs.}
\label{tab:multi_seed}
\small
\setlength{\tabcolsep}{6pt}
\begin{tabular}{llcc}
\toprule
Dataset & Backbone & Vanilla & +\ours \\
\midrule
DrivAerML & Transolver
& $0.3426 \pm 0.0843$
& $\mathbf{0.2356 \pm 0.0033}$ \\
& LinearNO
& $0.2405 \pm 0.0094$
& $\mathbf{0.2034 \pm 0.0096}$ \\
\midrule
NASA--CRM & Transolver
& $0.0980 \pm 0.0033$
& $\mathbf{0.0856 \pm 0.0037}$ \\
& LinearNO
& $0.0936 \pm 0.0013$
& $\mathbf{0.0849 \pm 0.0014}$ \\
\midrule
AirCraft & Transolver
& $0.1442 \pm 0.0264$
& $\mathbf{0.1244 \pm 0.0251}$ \\
& LinearNO
& $0.0756 \pm 0.0063$
& $\mathbf{0.0473 \pm 0.0038}$ \\
\midrule
DTCHull & Transolver
& $0.1491 \pm 0.0058$
& $\mathbf{0.1403 \pm 0.0063}$ \\
& LinearNO
& $0.1442 \pm 0.0013$
& $\mathbf{0.1400 \pm 0.0059}$ \\
\midrule
Car--Crash & Transolver
& $0.1875 \pm 0.0012$
& $\mathbf{0.1710 \pm 0.0010}$ \\
& LinearNO
& $0.1874 \pm 0.0015$
& $\mathbf{0.1819 \pm 0.0008}$ \\
\bottomrule
\end{tabular}
\end{table}

As shown in Table~\ref{tab:multi_seed}, \ours achieves lower mean prediction errors across all ten backbone--dataset combinations. The improvements are particularly notable for Transolver on DrivAerML and LinearNO on AirCraft, with relative error reductions of 31.2\% and 37.4\%, respectively. Improvements are also observed on NASA--CRM, DTCHull, and Car--Crash, suggesting that the benefits of geometric alignment extend across different physical simulation tasks.

The variation across seeds further provides insight into training reliability. On DrivAerML, Transolver with \ours exhibits a considerably smaller standard deviation than Vanilla, indicating more consistent results in this setting. For other configurations, such as DTCHull with LinearNO, the improvement is relatively modest compared with the observed variation. While three seeds are insufficient to establish statistical significance for every comparison, the consistently lower mean errors provide additional evidence that the improvements are not limited to the original training runs.

\subsection{Flow-field Visualization}
\label{app:flow_showcase}

\begin{figure*}[h]
\centering
\includegraphics[width=0.96\textwidth]{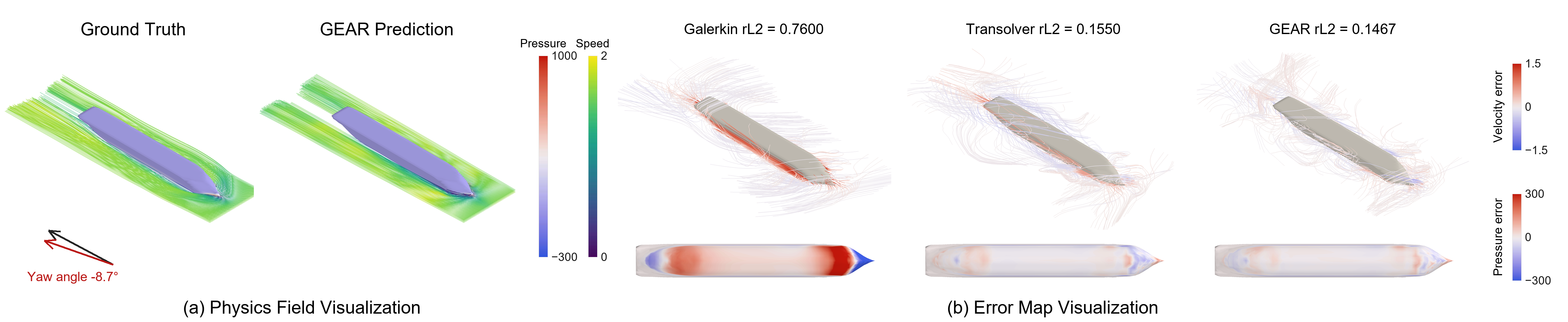}
\vspace{2pt}
\includegraphics[width=0.96\textwidth]{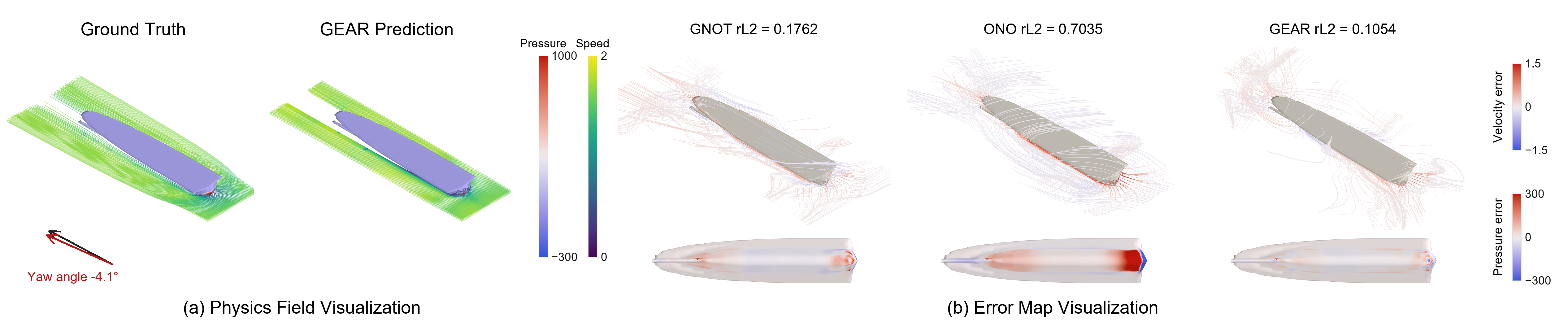}
\vspace{2pt}
\includegraphics[width=0.96\textwidth]{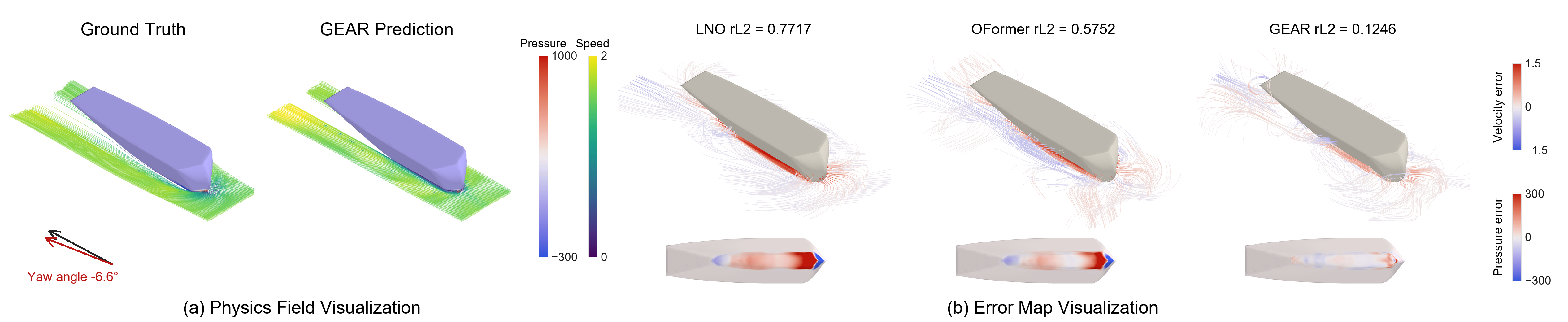}
\caption{Flow-field prediction showcase on three DTCHull test geometries using different neural operator backbones and \ours.}
\label{fig:showcase_dtchull}
\end{figure*}

\begin{figure*}[h]
\centering
\includegraphics[width=0.96\textwidth]{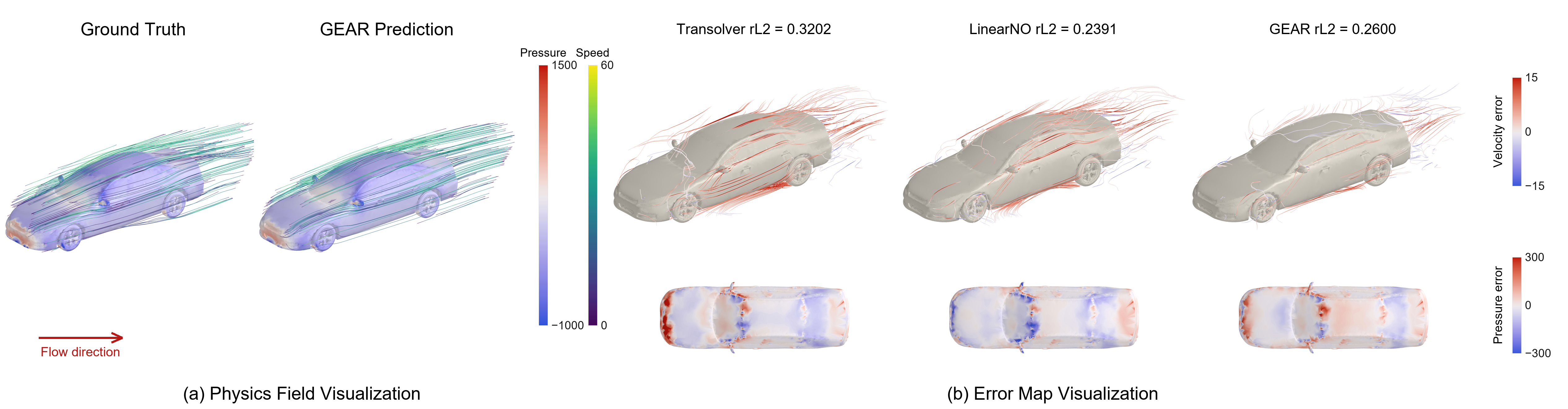}
\vspace{2pt}
\includegraphics[width=0.96\textwidth]{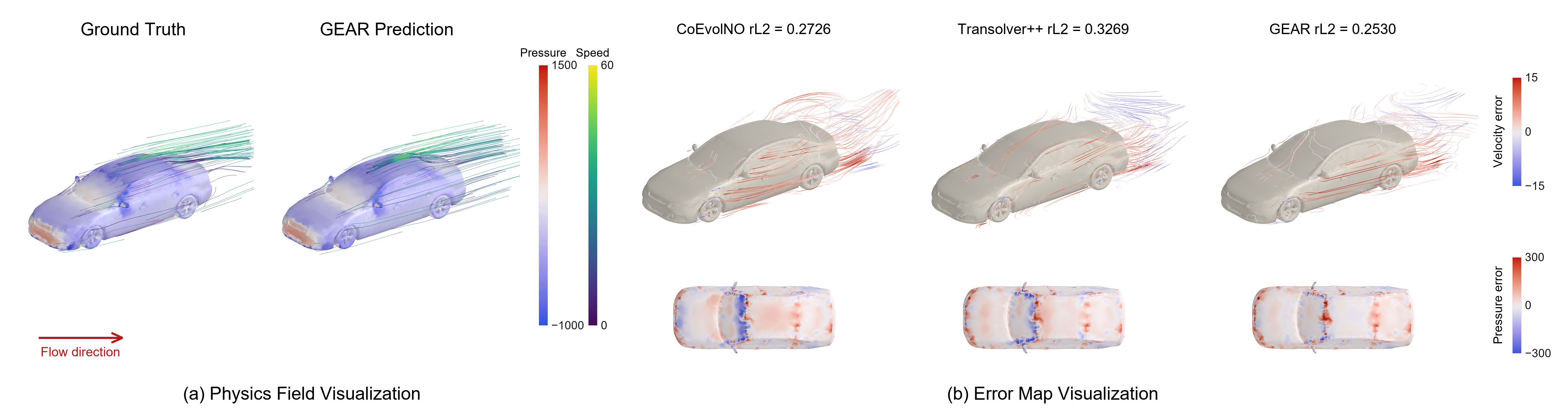}
\vspace{2pt}
\includegraphics[width=0.96\textwidth]{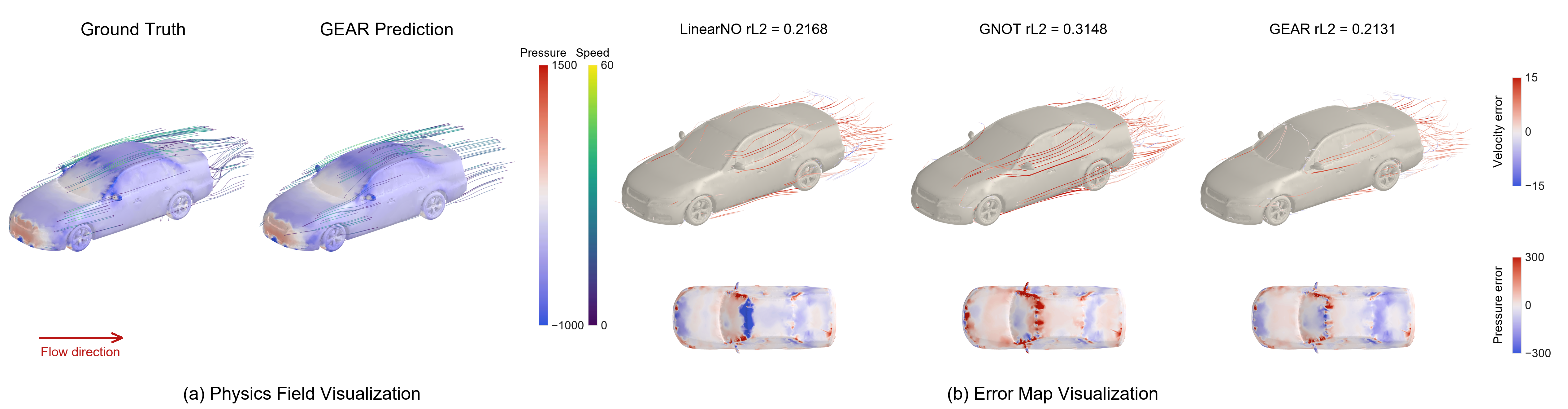}
\caption{Flow-field prediction showcase on three DrivAerML test geometries using different neural operator backbones and \ours.}
\label{fig:showcase_drivaer}
\end{figure*}

We provide additional flow-field visualizations on DTCHull and DrivAerML to complement the point-wise error maps in the main paper. Figures~\ref{fig:showcase_dtchull} and~\ref{fig:showcase_drivaer} jointly visualize the predicted physical fields, surrounding flow structures, and spatial error distributions for several representative test geometries and operator backbones. This provides a more direct view of how the learned representations affect the reconstructed flow beyond the aggregate relative $L_2$ metric.

For DTCHull, the three examples cover different hull geometries and yaw conditions. The predicted pressure fields and surrounding streamlines from \ours remain close to the reference solutions, while the corresponding error maps show reduced discrepancies around the hull and downstream wake compared with the selected baselines. The improvements are also visible in the underside pressure distributions, where large localized errors produced by some backbones are noticeably reduced. These examples suggest that relational geometric guidance helps preserve geometry-dependent flow organization rather than only improving a single scalar metric.

The DrivAerML examples show a similar pattern across different vehicle geometries. Most models recover the dominant external-flow structure, while the main differences appear in localized wake regions and surface-pressure errors. \ours generally reduces these concentrated discrepancies while maintaining the large-scale flow pattern, although the relative improvement varies across backbone and case. This is consistent with the quantitative results, where the benefit of geometric alignment is systematic but not uniform across operator architectures.

\end{document}